\documentclass[lettersize,journal]{IEEEtran}
\usepackage{amsmath,amssymb,amsfonts,mathtools}
\usepackage{algorithm}
\usepackage{algorithmic}
\usepackage{array}
\usepackage{booktabs}
\usepackage{multirow}
\usepackage{graphicx}
\usepackage{textcomp}
\usepackage{stfloats}
\usepackage{url}
\usepackage{cite}
\usepackage{xcolor}
\usepackage[hidelinks]{hyperref}
\newtheorem{remarkx}{Remark}

\newif\ifshowmarks
\showmarkstrue
\definecolor{prelimblue}{HTML}{1F5FBF}
\ifshowmarks
  
  \newcommand{\tbd}[1]{\textcolor{red}{[#1]}}
\else
  
  \newcommand{\tbd}[1]{}
\fi

\ifdefined\pdfsuppressptexinfo\pdfsuppressptexinfo=-1\fi
\hypersetup{pdftitle={Efficient Task-Space Control of Bellows-Actuated Soft Robotic Arms via Configuration-Aware Prediction},pdfauthor={Yu Mei, Shangyuan Yuan, Xiaobo Tan}}

\begin{document}
\title{\fontsize{22}{26}\selectfont Efficient Task-Space Control of Bellows-Actuated Soft\\ Robotic Arms via Configuration-Aware Prediction}

\author{Yu~Mei,~\IEEEmembership{Graduate~Student~Member,~IEEE}, Shangyuan~Yuan,~\IEEEmembership{Graduate~Student~Member,~IEEE}, and~Xiaobo~Tan,~\IEEEmembership{Fellow,~IEEE}%
\thanks{This research was supported by National Science Foundation award CNS~2237577.}%
\thanks{The authors are with the Department of Electrical and Computer Engineering, Michigan State University, East Lansing, MI 48823 USA (e-mail: meiyu1@msu.edu; e-mail: yuanshan@msu.edu; xbtan@egr.msu.edu).}%
\thanks{This article has supplementary downloadable multimedia material, three videos of the experiments, provided by the authors.}%
}

\markboth{}%
{Mei \MakeLowercase{\textit{et al.}}: Efficient Task-Space Control of Bellows-Actuated Soft Robotic Arms via Configuration-Aware Prediction}

\IEEEaftertitletext{\vspace{-1\baselineskip}}
\maketitle

\begin{abstract}
Soft robotic arms offer safe and compliant manipulation across diverse applications. However, most offer limited axial deformation and payload, restricting their workspace and applications. In this article, we introduce a modular soft robotic arm constructed from 3D-printed pneumatic bellows, whose segments achieve a 3.2 length ratio, a 92.9$^{\circ}$ bending angle, and an axial payload-to-weight ratio of 101. Nevertheless, task-space control of such nonlinear, redundant arms faces a sensing dilemma: shape sensors suffer from occlusion or compromise compliance, whereas tip-only sensing leaves the internal configuration undetermined. We therefore develop a configuration-aware task-space model predictive control (MPC) framework that does not require internal shape sensing. An extended piecewise constant curvature model derived from Euler--Lagrange dynamics incorporates axial extensibility, direction- and pressure-dependent stiffness, and pneumatic dynamics. Propagated by this model and corrected by tip measurements, the configuration estimate conditions the predictions of nonlinear and linear time-varying (LTV) MPCs. In experiments with one to three segments, the LTV-MPCs reduce open-loop tracking error by up to 29\%. With more segments, the nonlinear MPC's computation outgrows the 20-ms control period, whereas the single-anchor LTV-MPC remains real-time, up to 47 times faster with up to 53\% lower error. Demonstrations highlight its potential for agricultural and laboratory automation.
\end{abstract}


\section{Introduction}
\label{sec:intro}
\begin{figure*}[t]
\centering
\includegraphics[width=0.95\textwidth]{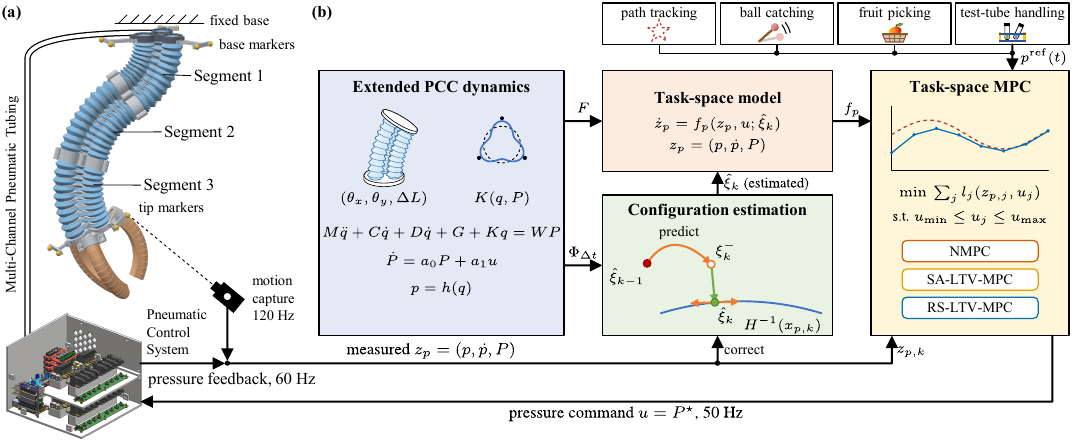}
\caption{Overview. (a) Illustration of the three-segment bellows arm with a soft gripper, whose base and tip are tracked by motion capture, and the pneumatic control system, which drives each chamber through its own line. (b) Control framework. The extended PCC dynamics provide the tip dynamics $F$ and the flow $\Phi_{\Delta t}$, which advances the configuration-space state, the unmeasured PCC configuration and velocity, over one control period. The configuration estimation propagates this state with $\Phi_{\Delta t}$ and corrects it with the measured tip state. Because the tip state alone does not determine the tip acceleration, the estimate $\hat\xi_k$ conditions the task-space model $f_p$, which three MPCs use to follow the task reference $p^{\mathrm{ref}}(t)$.}
\label{fig:overview}
\end{figure*}

\IEEEPARstart{S}{oft} robotic arms have attracted increasing attention owing to their intrinsic compliance and adaptability~\cite{rus2015design,laschi2016soft}, which enable safe interaction with humans and delicate objects in unstructured environments, as in minimally invasive surgery~\cite{ranzani2016soft,shi2025static}, underwater manipulation~\cite{gong2021soft}, and agricultural harvesting~\cite{yang2025high}. Pneumatically actuated soft robots are particularly attractive because they can combine lightweight construction with high payload-to-weight ratios \cite{mei2026bipneu}. Most of them achieve a bending range sufficient for dexterous manipulation by selectively constraining strain in the chamber walls, as in the widely used fiber-reinforced actuators~\cite{polygerinos2015modeling,bruder2021,ranzani2016soft,nguyen2019fabric,mcmahan2006field,gong2021soft,ansari2017towards,nguyen2019soft,giannaccini2018novel,cianchetti2014soft,giri2011continuum,walker2005continuum} and pneumatic network (PneuNet) actuators~\cite{jiang2016design,papadakis2024octopus,jiang2021hierarchical,della2020model}. However, arms built from such strain-constrained chambers exhibit limited and mostly unidirectional axial deformation, as the comparison in Section~\ref{sec:design_cap} shows. Corrugated bellows designed for bidirectional actuation overcome this limitation: they extend as their folds open under positive gauge pressure and contract as the folds close under vacuum~\cite{hashem2020design}.  With independently actuated bellows arranged in parallel, soft robotic arms can achieve simultaneous axial deformation with bending motion, expanding their reachable workspaces~\cite{falkenhahn2015dynamic,li2024disturbance,liang2024design,huang2024foam,li20223d,hong2026model,fan2024vacuum,meng2023spring,ku2024soft,xie2023soft,chen2019design,tawk20193d,yao2025jammit,tang2023performance,takane2016mechanical}. Nevertheless, achieving both large deformation and high load-bearing capacity remains challenging, as increased flexibility often comes at the expense of structural stability and payload capability.

The features that make bellows attractive also make bellows-actuated arms difficult to model and control. Most work on such arms has addressed mechanical design~\cite{xie2023soft,chen2019design,tawk20193d,yao2025jammit,tang2023performance,takane2016mechanical}, shape sensing~\cite{fan2024vacuum,meng2023spring,hong2026model,ku2024soft}, and kinematic or quasi-static modeling~\cite{li2024disturbance,liang2024design,huang2024foam,hong2026model,li20223d}. In contrast, dynamic modeling and control remain comparatively underexplored because large axial deformation couples extension and bending dynamics, while the folding and unfolding of bellows corrugations introduce nonlinear and asymmetric elastic responses. Moreover, for three parallel bellows, the bending stiffness depends on the bending direction and pressurization, while large chamber-volume variations introduce pneumatic lags that must be accounted for in dynamic control~\cite{tawk20193d,mei2026bipneu}. These complexities make it challenging to develop a comprehensive dynamic model that accurately captures all coupled physical effects. Furthermore, extending such a model to multisegment arms while maintaining computational tractability for real-time model-based control remains an unresolved problem.

Extensive research has addressed dynamic modeling and model-based control of soft continuum arms~\cite{armanini2023soft,dellasantina2023}. Modeling approaches range from Cosserat-rod formulations~\cite{boyer2021dynamics,till2019real}, which capture distributed deformation at the cost of spatial integration or discretization, to piecewise constant curvature (PCC) models~\cite{della2020improved,webster2010design}, which describe each segment with only a few generalized coordinates. PCC dynamics have been derived through two principal approaches. The first matches each segment to an augmented rigid-body chain, allowing standard rigid-body algorithms to generate the equations of motion~\cite{katzschmann2019dynamic,della2020model}. However, representing a three-dimensional segment can require up to ten joints~\cite{katzschmann2019dynamic}, increasing computational cost, while these formulations assume fixed segment lengths and constant elastic stiffness. Alternatively, the dynamics can be derived directly from the Euler--Lagrange equations. Falkenhahn et al.~\cite{falkenhahn2015dynamic} developed lumped-mass dynamics for the bellows-actuated Bionic Handling Assistant and subsequently applied them to feedback-linearized PD control of the bellows lengths~\cite{falkenhahn2017dynamic}. Godage et al.~\cite{godage2016dynamics} derived variable-length multisection dynamics for pneumatic-muscle arms, focusing on dynamic simulation rather than closed-loop control. More recently, an Euler--Lagrange model incorporating variable stiffness was developed for an inextensible bellows-actuated arm, with linearized feedforward and PID feedback control~\cite{pilch2026dynamic}. Among these approaches, Lagrangian PCC models are particularly attractive for real-time model-based control because their dynamics can be derived directly from segment energies and have enabled dynamic feedback control~\cite{katzschmann2019dynamic,della2020model}. Their computational efficiency has also motivated model predictive control (MPC) of pneumatic soft arms~\cite{spinelli2022unified,mei2023simultaneous}, which enables predictive trajectory tracking while explicitly handling pressure limits and task-space constraints. However, the PCC models underlying these MPC formulations assume fixed segment lengths, excluding the axial deformation of bellows, which becomes significant for our segments with a length ratio of 3.2 (Section~\ref{sec:design_cap}). Incorporating such extensibility and the coupled mechanical and pneumatic effects of bellows increases model complexity, while MPC demands repeated model evaluations and differentiations within each control period. Therefore, rather than developing an entirely new general-purpose dynamic formulation, this work builds upon established modeling approaches to develop a computationally tractable, physics-based model that captures these coupled effects for real-time MPC of bellows-actuated soft arms.

Beyond the modeling and computational challenges, multisegment arms pose a further sensing challenge for dynamic task-space control. All of the model-based controllers discussed above rely on internal configuration feedback, obtained from the poses of individual segments~\cite{katzschmann2019dynamic,spinelli2022unified,della2020model}, the lengths of individual bellows~\cite{falkenhahn2017dynamic}, or inertial measurements along the arm~\cite{pilch2026dynamic}. An arm with $n$ segments and three independently actuated chambers per segment has $3n$ inputs for a three-dimensional tip position, making it kinematically redundant and overactuated when $n>1$. Multiple internal configurations can place the tip at the same position yet respond differently to identical pressures. Accurate prediction of tip motion therefore depends on the configuration and velocity of every segment, which are difficult to measure on a soft arm. Motion capture~\cite{katzschmann2019dynamic,spinelli2022unified,della2020model} requires markers on individual segments, which may become occluded when placed near the backbone, whereas extended mounts can restrict bending deformation. Meanwhile, embedded sensors~\cite{ku2024soft,meng2023spring,pilch2026dynamic} increase fabrication and wiring complexity and may compromise compliance. In contrast, tip-only sensing requires only a single marker or end-effector sensor without modifying the arm structure. However, dynamic task-space control of a redundant arm with tip-only sensing requires predicting motion from internal states that are not directly measured.

Data-driven control offers an alternative approach to this sensing challenge. By learning predictive dynamics from actuator inputs and sparse measurements such as tip position, it can reduce the need for direct measurements of the arm’s internal configuration. Representative methods include Koopman-based MPC~\cite{bruder2021,lv2025multisegment}, MPC with physics-informed neural networks~\cite{habich2025generalizable}, autoencoder-based latent representations for visual feedback control~\cite{liu2026neural}, and data-enabled predictive control using measured trajectories~\cite{wang2026velocity}. However, these approaches often require substantial data collection and training to identify suitable predictive models or latent representations. Moreover, changes in segment count or geometry may invalidate learned dynamics, requiring additional data collection and model retraining. These limitations motivate physics-based task-space MPC that combines sparse feedback with reusable segment-level dynamic models.

In this article, we develop a configuration-aware task-space MPC framework for extensible bellows-actuated soft arms that uses only tip and chamber-pressure feedback, as shown in Fig.~\ref{fig:overview}. We first design a modular arm from 3D-printed bellows and then extend the fixed-length Lagrangian PCC dynamics of~\cite{della2020model,katzschmann2019dynamic,mei2023simultaneous} to extensible segments: the length change of each segment becomes a generalized coordinate in a singularity-free parametrization, and the model adds direction- and pressure-dependent stiffness and pneumatic actuation dynamics. To account for unmeasured internal motion, the model propagates a configuration and velocity estimate, which tip measurements correct and the task-space predictor uses to evaluate the dynamics. On this basis, we formulate nonlinear and linear time-varying (LTV) MPCs in tip and pressure variables, with model parameters identified on one segment and reused across assemblies of identical modules, and we validate the framework on hardware with up to three segments. The main contributions are as follows.
\begin{enumerate}
\item A modular soft arm of 3D-printed bellows whose segments, with a length ratio of 3.2, a bending angle of 92.9$^{\circ}$, and an axial payload of about 100 times their weight, lie on the Pareto frontier of the flexibility--load tradeoff among 26 reported soft arms.
\item An extended PCC dynamic model that generalizes fixed-length Euler--Lagrange PCC dynamics to extensible segments in singularity-free coordinates and adds pressure dynamics and a direction- and pressure-dependent bending stiffness derived from the threefold symmetry of the bellows layout.
\item A configuration-aware task-space prediction model that, because the tip state of a redundant arm does not determine its acceleration, carries the missing information in a physically grounded configuration and velocity estimate, propagated by the model dynamics and corrected by tip measurements.
\item Three task-space MPCs built on this model, namely nonlinear MPC (NMPC), single-anchor LTV-MPC (SA-LTV-MPC), and reference-scheduled LTV-MPC (RS-LTV-MPC), validated on hardware with up to three segments. On hardware, the LTV-MPCs reduce the tracking RMSE of open-loop feedforward by up to 29\%, 10\%, and 22\% for one, two, and three segments, SA-LTV-MPC runs in real time at 50~Hz with three segments, and the framework supports moving-ball catching, fruit pick-and-place, and test-tube rearrangement with a soft gripper.
\end{enumerate}

The rest of this article is organized as follows. Section~\ref{sec:design} describes the design and capabilities of the bellows arm. Section~\ref{sec:taskspace} formulates the task-space control problem and shows the configuration ambiguity under tip-only sensing. Section~\ref{sec:model} develops the extended PCC dynamic model. Section~\ref{sec:prediction} estimates the configuration and builds the configuration-aware task-space prediction model, and Section~\ref{sec:control} designs the three MPCs. Section~\ref{sec:platform} describes the experimental platform and the identification of the model on a single segment and reports the hardware experiments and the demonstrations, and Section~\ref{sec:conclusion} concludes this article and discusses the future works.

\section{Bellows-Actuated Soft Robotic Arm}
\label{sec:design}
In this section, we present a modular soft robotic arm built from 3D-printed pneumatic bellows and designed for large vertical reach, high payload capacity, and compliant manipulation.

\subsection{Design Concept and Fabrication}
\label{sec:design_concept}
The arm uses identical bellows as its actuation units, which extend under positive pressure, contract under negative pressure, and bend a segment under differential pressurization. Each bellows is printed from thermoplastic polyurethane (TPU~82A, Filaflex, Recreus) by fused deposition modeling on a desktop 3D printer (A1, Bambu Lab). The printed bellows are airtight under both positive and negative pressures without additional sealing.

\begin{figure}[t]
\centering
\includegraphics[width=\columnwidth]{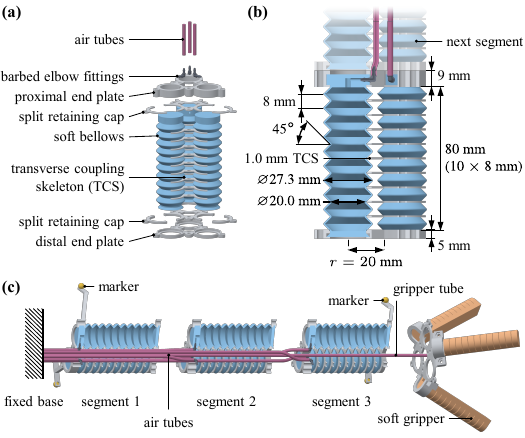}
\caption{Design and assembly of the modular bellows-actuated soft robotic arm.
(a) Exploded view of a single segment showing the main structural components.
(b) Cross-sectional view illustrating the segment dimensions and internal pneumatic connections.
(c) Assembly of the three-segment manipulator and a three-finger soft gripper.}
\label{fig:cad}
\end{figure}

As illustrated in Fig.~\ref{fig:cad}(a), each segment consists of three identical bellows symmetrically arranged at 120$^{\circ}$ intervals around the central axis, with a radial offset of $r=20$~mm. The bellows are secured between two end plates 3D-printed from rigid polylactic acid (PLA), which provide the structural interfaces for modular assembly. As shown in Fig.~\ref{fig:cad}(b), each bellows contains 10 corrugations with a pitch of 8~mm, resulting in a nominal length of 80~mm. With proximal and distal end-plate thicknesses of 9 and 5~mm, respectively, the overall segment length is 94~mm. To improve structural stability and load-bearing capacity, thin rigid constraint discs, collectively termed the transverse coupling skeleton (TCS), are positioned at the corrugation roots and surround all three bellows. The TCS maintains the prescribed radial offset and angular spacing of the bellows along the segment, restricting relative lateral displacement and suppressing buckling between the end plates. This mechanical constraint improves load-bearing capability while promoting distributed bending under differential pressurization, resulting in an approximately constant-curvature deformation.

As shown in Fig.~\ref{fig:cad}(c), the complete manipulator is constructed by connecting identical segments in series and suspending the assembly from a fixed base. Each bellows is independently supplied through a dedicated pneumatic tube connected to a barbed elbow fitting on its proximal end plate. The tubes are routed through the hollow centers of the more proximal segments, which keeps the architecture compact and modular. A soft gripper comprising three pneumatically actuated fingers can be mounted at the distal end and operated through an additional independent pneumatic channel. Markers mounted on the proximal end plate of the first segment and on the distal end plate of the last segment are tracked by a motion capture system to measure the tip position relative to the base. The gauge pressures $P=(P_1,P_2,P_3)$ of the three bellows of each segment are regulated within $[-90,200]$~kPa by a bipolar-pressure pneumatic system, which is described with the experimental platform in Section~\ref{sec:platform}.

\begin{figure}[t]
\centering
\input{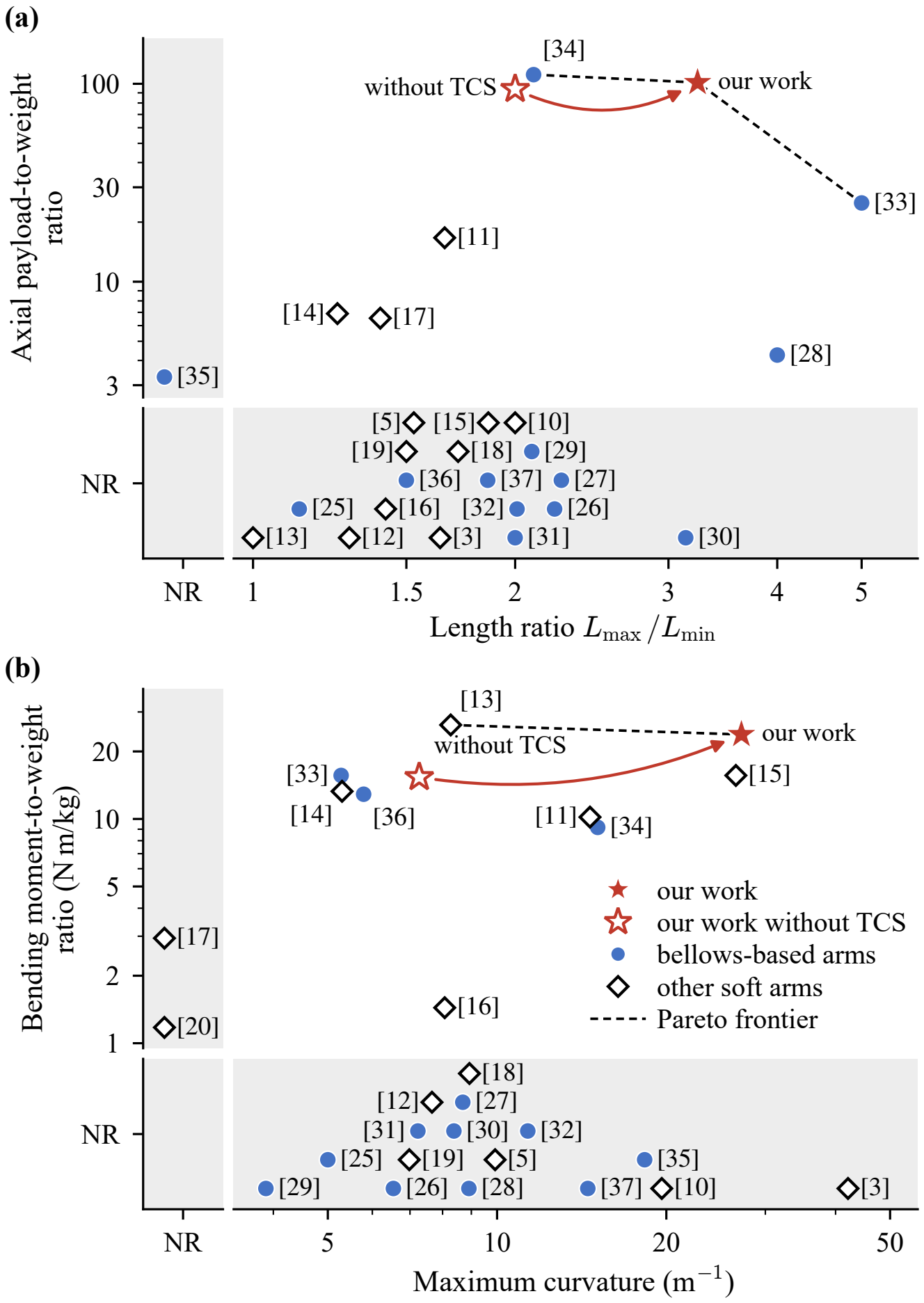}
\caption{Flexibility--load tradeoff of soft robotic arms reported in the literature~\cite{ranzani2016soft,yao2025jammit,hong2026model,li20223d,fan2024vacuum,ku2024soft,meng2023spring,liang2024design,huang2024foam,tang2023performance,xie2023soft,tawk20193d,chen2019design,takane2016mechanical,ansari2017towards,papadakis2024octopus,jiang2021hierarchical,gong2021soft,nguyen2019soft,nguyen2019fabric,giannaccini2018novel,jiang2016design,cianchetti2014soft,giri2011continuum,mcmahan2006field,walker2005continuum}. (a) Axial payload-to-weight ratio against the length ratio. (b) Bending moment-to-weight ratio against the maximum curvature. Platforms reporting only one metric lie in the shaded NR (not reported) bands, and dashed lines mark the Pareto frontiers of platforms reporting both. Some metrics are computed from data in the cited works.}
\label{fig:benchmark}
\end{figure}

\subsection{Capabilities}
\label{sec:design_cap}
\suppressfloats[t]
\begin{table}[t]
\centering
\caption{Measured Performance of One Segment}
\label{tab:segment}
\renewcommand{\arraystretch}{1.06}
\setlength{\tabcolsep}{3pt}
\footnotesize
\begin{tabular}{@{}lll@{}}
\toprule
Quantity & Value & Condition\\
\midrule
Neutral/max./min.\ length & 87/110/34~mm & uniform 0/200/$-90$~kPa\\
Maximum bending angle & 92.9$^{\circ}$ & $P=(-90,-90,200)$~kPa\\
Mass & 50~g & incl.\ plates\\
Axial payload (/weight) & 49.8~N (101) & $P=(-90,-90,-90)$~kPa\\
Transverse tip load & 13.7~N & $P=(-90,-90,200)$~kPa\\
Bending moment (/mass) & 1.19~N\,m (23.8/kg) & lever 87~mm\\
\bottomrule
\end{tabular}
\end{table}

\begin{figure}[t]
\centering
\includegraphics[width=\columnwidth]{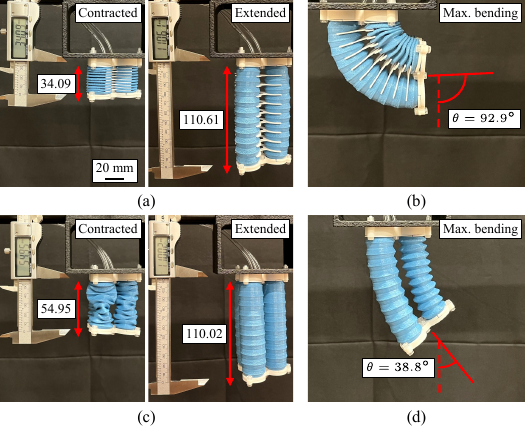}
\caption{Deformation capabilities of one segment with and without the transverse coupling skeleton (TCS).
(a) Axial contraction at $-90$~kPa and extension at 200~kPa with the TCS.
(b) Maximum bending with the TCS at $P=(-90,-90,200)$~kPa.
(c) Axial contraction at a uniform $-30$~kPa and extension at 200~kPa without the TCS.
(d) Maximum bending without the TCS at $P=(-30,100,100)$~kPa, the largest safe pressure input, beyond which the bellows buckle.}
\label{fig:capability}
\end{figure}

The developed arm combines a large vertical reach with a high load capacity in a light and low-cost structure, as shown in Fig.~\ref{fig:benchmark}. Table~\ref{tab:segment} summarizes the measured capabilities of a single segment. With a mass of 50~g, the segment achieves an axial length range of 34--110~mm, corresponding to a maximum-to-minimum length ratio of 3.2, and a maximum bending angle of 92.9$^{\circ}$, equivalent to a curvature of 27.2~m$^{-1}$. Load-cell measurements on the single-segment identification platform of Section~\ref{sec:sysid} yield an axial force of 49.8~N, approximately 101 times the segment weight, and a transverse tip force of 13.7~N. At the neutral segment length of 87~mm, the latter corresponds to a bending moment of 1.19~N\,m, or 23.8~N\,m/kg normalized by the segment mass.

The TCS substantially enhances these capabilities by suppressing lateral instability of the bellows under vacuum. As shown in Fig.~\ref{fig:capability}(c), the segment without the TCS exhibits buckling at $-30$~kPa, limiting its minimum length to approximately 55~mm. In contrast, the TCS maintains the alignment of the bellows during contraction, allowing the segment to reach 34~mm at $-90$~kPa, as shown in Fig.~\ref{fig:capability}(a). Consequently, the achievable length ratio increases from 2.0 to 3.2. The improved structural stability also permits a larger differential pressure across the bellows, increasing the maximum bending angle from 38.8$^{\circ}$ to 92.9$^{\circ}$ and the maximum curvature from 7.3 to 27.2~m$^{-1}$, as illustrated in Fig.~\ref{fig:capability}(d) and (b). Meanwhile, the axial payload-to-weight ratio increases from 94 to 101, and the mass-normalized bending moment increases from 15.4 to 23.8~N\,m/kg.

Fig.~\ref{fig:benchmark} compares these capabilities with those of 26 soft robotic arms reported in the literature~\cite{ranzani2016soft,yao2025jammit,hong2026model,li20223d,fan2024vacuum,ku2024soft,meng2023spring,liang2024design,huang2024foam,tang2023performance,xie2023soft,tawk20193d,chen2019design,takane2016mechanical,ansari2017towards,papadakis2024octopus,jiang2021hierarchical,gong2021soft,nguyen2019soft,nguyen2019fabric,giannaccini2018novel,jiang2016design,cianchetti2014soft,giri2011continuum,mcmahan2006field,walker2005continuum}. The red arrows highlight the improvements achieved by incorporating the TCS. Although large deformation and high load capacity are often competing design objectives in soft manipulators, the developed segment lies on the Pareto frontier in both flexibility--load comparisons and is the only evaluated platform ranked among the top three across all four metrics.

\section{Task-Space Control Problem}
\label{sec:taskspace}
This section states the control problem and shows that the tip measurements alone do not determine the task-space dynamics of a redundant arm, which motivates estimating its configuration-space state.

\subsection{Problem Statement}
\label{sec:problem}
The control objective is task-space tracking, in which the tip of the arm follows a reference trajectory $p^{\mathrm{ref}}(t)$. The arm has $n$ segments with three chambers each, and the indices $i$, $j$, and $k$ refer to segments, chambers, and sampling instants. The tip position $p\in\mathbb{R}^3$ and the chamber pressures $P\in\mathbb{R}^{3n}$ are measured, and the tip velocity $\dot p$ is obtained by finite differences, so the measured state is $z_p=[p^{\top},\dot p^{\top},P^{\top}]^{\top}\in\mathbb{R}^{6+3n}$, which contains the task-space state $x_p=[p^{\top},\dot p^{\top}]^{\top}$. The controller computes the pressure commands $u=P^{\star}\in[u_{\min},u_{\max}]^{3n}$ at a fixed rate such that the tip tracks the reference, without measuring the internal configuration of the arm. The commands are inputs, and the measured pressures $P$ follow them with the lag of the pneumatic system, so $P$ is part of the state and $u$ is not. A task-space predictive controller therefore needs a model that predicts the tip from $z_p$ and the candidate commands $u$ over the horizon. Ideally, this model would be memoryless, with the measured state $z_p$ as its only state, as follows:
\begin{equation}
\dot z_p=f_p(z_p,u)=\begin{bmatrix}\dot p\\ f_{\mathrm{tip}}(p,\dot p,P)\\ f_{\mathrm{pneu}}(P,u)\end{bmatrix},
\label{eq:memoryless}
\end{equation}
where $f_{\mathrm{tip}}$ gives the tip acceleration from the current measurements alone and $f_{\mathrm{pneu}}$ models the pressure dynamics of the pneumatic system, through which the commands $u$ enter.

\subsection{Configuration Ambiguity Under Tip-Only Sensing}
\label{sec:ambiguity}
Completing the memoryless model of Eq.~\eqref{eq:memoryless} requires its two functions. The pressure dynamics $f_{\mathrm{pneu}}$ are typically captured by a first-order lag~\cite{mei2023simultaneous}, whose parameters can be identified from experiments, as detailed in the next section. Besides, the tip acceleration follows from the dynamics of the arm. As in PCC~\cite{dellasantina2023} models and strain-based Cosserat-rod~\cite{boyer2021dynamics}, these dynamics can be written in generalized coordinates ${q\in\mathbb{R}^{n_q}}$ as follows:
\begin{equation}
M(q)\,\ddot q=\eta(q,\dot q,P),
\label{eq:lagrange}
\end{equation}
where $M(q)$ is the inertia matrix and the net generalized force $\eta$ collects the actuation, elastic, damping, gravitational, and Coriolis forces. With the forward kinematics $p=h(q)$ and the tip Jacobian $J(q)=\partial h/\partial q\in\mathbb{R}^{3\times n_q}$, the tip velocity is $\dot p=J(q)\,\dot q$, and the tip acceleration can be formulated as follows:
\begin{equation}
\ddot p=J(q)\,\ddot q+\dot J(q,\dot q)\,\dot q,\qquad
\dot J(q,\dot q)=\sum_{l=1}^{n_q}\frac{\partial J(q)}{\partial q_l}\,\dot q_l.
\label{eq:pddot_chain}
\end{equation}
Substituting $\ddot q=M^{-1}(q)\,\eta(q,\dot q,P)$ from Eq.~\eqref{eq:lagrange} expresses the tip acceleration in terms of the configuration-space state $(q,\dot q)$ and the pressures $P$ as follows:
\begin{equation}
\ddot p=J(q)\,M^{-1}(q)\,\eta(q,\dot q,P)+\dot J(q,\dot q)\,\dot q=:F(q,\dot q,P).
\label{eq:pddot}
\end{equation}

\begin{figure}[t]
\centering
\includegraphics[width=\columnwidth]{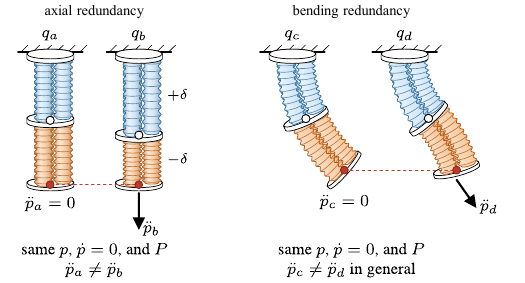}
\caption{Configuration ambiguity under tip-only sensing. Two pairs of two-segment configurations share identical tip positions, zero velocities, and chamber pressures but exhibit different tip accelerations.}
\label{fig:ambiguity}
\end{figure}

A memoryless model has only the current measurements $z_p$. Because physical models typically provide the dynamics in configuration space, the most direct choice of $f_{\mathrm{tip}}$ evaluates $F$ at a configuration-space state recovered from the measured tip state by inverse kinematics, $q=h^{-1}(p)$, as follows:
\begin{equation}
f_{\mathrm{tip}}(p,\dot p,P)=F\big(h^{-1}(p),J^{-1}\dot p,P\big).
\label{eq:gamma_ik}
\end{equation}
If $h$ is invertible, which requires $n_q=3$, the inverse kinematics recovers $(q,\dot q)$ uniquely from $(p,\dot p)$, so that $f_{\mathrm{tip}}(p,\dot p,P)=F(h^{-1}(p),J^{-1}\dot p,P)$ is exact. For $n\ge2$ segments, $n_q>3$ and the arm is redundant. The configurations that place the tip at $p$ then form the self-motion manifold ${h^{-1}(p)=\{q: h(q)=p\}}$, along which the arm moves without moving its tip. Where $J(q)$ has full rank, this set is $(n_q-3)$-dimensional, and infinitely many velocities $\dot q$ satisfy ${J(q)\,\dot q=\dot p}$, so the configuration-space state $(q,\dot q)$, on which $F$ depends, cannot be uniquely determined from the measurements $(p,\dot p,P)$ alone. 

Fig.~\ref{fig:ambiguity} illustrates this ambiguity for two segments with two pairs of configurations that share the tip position, a zero tip velocity, and the chamber pressures at one instant without being equilibria of the arm. The straight $q_a$ and $q_b$ divide the same total length differently between the segments, and the C-shaped $q_c$ and the S-shaped $q_d$ reach the same tip position with different bending, so each pair yields one measurement but, in general, two tip accelerations, of which a memoryless model can reproduce at most one. Where the arm lies on the self-motion manifold is determined by its past motion rather than by the current measurements, so a task-space model of a redundant arm needs a memory of the configuration. We carry this memory in the configuration-space state $\xi=(q,\dot q)$ of a physical model in the form of Eq.~\eqref{eq:lagrange}. The model dynamics propagate this state from one sampling instant to the next and the tip measurement corrects it, as shown in Fig.~\ref{fig:overview}(b), and the model parameters, identified on a single segment, serve arms with any number of segments.

\section{Extended PCC Dynamics}
\label{sec:model}
To account for the large axial deformation of our arm (length ratio of 3.2), we extend existing fixed-length Lagrangian PCC models~\cite{spinelli2022unified,mei2023simultaneous} by adding an axial deformation coordinate to the two bending coordinates of each segment. The resulting parametrization has $n_q=3n$ generalized coordinates and remains nonsingular at zero curvature. The equations of motion in Eq.~\eqref{eq:lagrange} are obtained in closed form, enabling repeated evaluation within each control period for state estimation and MPC.

\subsection{Singularity-Free Extensible Kinematics}
\label{sec:model_kinematics}
\begin{figure}[t]
\centering
\includegraphics[width=\columnwidth]{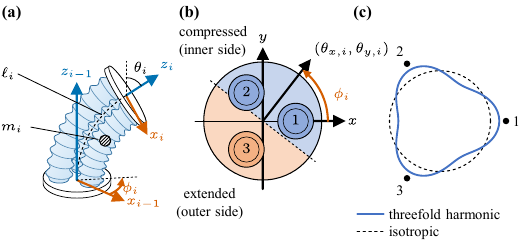}
\caption{Extended PCC model of one segment, (a) extensible segment, (b) cross section with the bending vector, and (c) bending stiffness over the bending direction for illustrative values, threefold (solid) and isotropic (dashed).}
\label{fig:model}
\end{figure}

Each segment is assumed to deform with constant curvature and uniform axial strain, without torsion and shear, so that its backbone is a circular arc of variable length to which the end plates remain perpendicular~\cite{webster2010design}, which the TCS supports. As shown in Fig.~\ref{fig:model}(a), the configuration of segment $i\in\{1,\dots,n\}$ is defined as follows:
\begin{equation}
q_i=[\theta_{x,i},\ \theta_{y,i},\ \Delta L_i]^{\top},\quad
q=[q_1^{\top},\dots,q_n^{\top}]^{\top}\in\mathbb{R}^{3n},
\label{eq:q}
\end{equation}
where $\Delta L_i$ is the change of the backbone length $\ell_i=L_0+\Delta L_i$ about its neutral value $L_0=87$~mm, and the bending vector $(\theta_{x,i},\theta_{y,i})=\theta_i(\cos\phi_i,\sin\phi_i)$ has the bending angle $\theta_i$ as magnitude and points in the bending direction $\phi_i$, measured from the $x$ axis of the base frame of the segment, as shown in Fig.~\ref{fig:model}(b). Unlike the polar pair $(\phi_i,\theta_i)$, which is singular at the straight configuration, where $\phi_i$ is undefined, the bending vector maps this configuration to the single point $(0,0)$, and replacing the polar pair by the bending vector in the classical PCC transformation~\cite{webster2010design} gives the base-to-tip transformation of segment $i$ as follows:
\begin{equation}
T_i=\begin{bmatrix} R_i & p_i\\ 0 & 1\end{bmatrix},\quad
\left\{
\begin{aligned}
\omega_i&=[-\theta_{y,i},\ \theta_{x,i},\ 0]^{\top},\\
R_i&=I_3+s_1\,\omega_i^{\wedge}+s_2\big(\omega_i^{\wedge}\big)^{2},\\
p_i&=\ell_i\,[s_2\theta_{x,i},\ s_2\theta_{y,i},\ s_1]^{\top},
\end{aligned}
\right.
\label{eq:Ti}
\end{equation}
where $\omega_i$ is the rotation vector, with $\lVert\omega_i\rVert=\theta_i$, $(\cdot)^{\wedge}$ maps a vector to its skew-symmetric matrix, $R_i=\exp(\omega_i^{\wedge})$ follows Rodrigues' rotation formula, and $s_1$ and $s_2$, evaluated at $\theta_i$, are two of the scalar functions defined as follows:
\begin{equation}
s_1(\theta)=\frac{\sin\theta}{\theta},\;\;
s_2(\theta)=\frac{1-\cos\theta}{\theta^2},\;\;
s_3(\theta)=\frac{\theta-\sin\theta}{\theta^3}.
\label{eq:sfun}
\end{equation}
They are analytic and equal $1$, $\tfrac12$, and $\tfrac16$ at $\theta=0$, so Eq.~\eqref{eq:Ti} is analytic in $q_i$, including $\theta_i=0$, and coincides with the classical transformation for $\theta_i>0$. With the base pose $T_B$, the chain $T_BT_1\cdots T_n$ gives the tip position $p=h(q)$ and the tip Jacobian $J$ in closed form. The axis of bellows $j\in\{1,2,3\}$ lies at the radius $r$ and the angle $\alpha_j=2\pi(j-1)/3$ from the $x$ axis, as shown in Fig.~\ref{fig:model}(b), so its length is given as follows:
\begin{align}
\ell_{i,j}(q_i)&=\ell_i-r\left(\cos\alpha_j\,\theta_{x,i}+\sin\alpha_j\,\theta_{y,i}\right)\nonumber\\
&=\ell_i-r\,\theta_i\cos(\phi_i-\alpha_j).
\label{eq:fiber}
\end{align}

\subsection{Euler--Lagrange Dynamics}
\label{sec:model_EL}
The inertial and gravitational terms extend the Lagrangian PCC models of~\cite{mei2023simultaneous} to extensible segments. The mass $m_i$ of segment~$i$ is lumped at the centroid of its backbone arc, and rotational kinetic energy is neglected. In the base frame of the segment, this local center-of-mass position is given as follows:
\begin{equation}
p_{i\text{-CoM}}^{i-1}(q_i)=\ell_i\begin{bmatrix}s_3(\theta_i)\,\theta_{x,i}\\ s_3(\theta_i)\,\theta_{y,i}\\ s_2(\theta_i)\end{bmatrix}.
\label{eq:com}
\end{equation}
It lies on the axis at $[0,0,\ell_i/2]^{\top}$ for a straight segment and moves to the inner side of the arc as the segment bends, as shown in Fig.~\ref{fig:model}(a). Its world position is obtained from the preceding transformations as follows:
\begin{equation}
\begin{bmatrix}p_{i\text{-CoM}}(q)\\ 1\end{bmatrix}=T_BT_1\cdots T_{i-1}\begin{bmatrix}p_{i\text{-CoM}}^{i-1}(q_i)\\ 1\end{bmatrix}.
\label{eq:com_world}
\end{equation}
Its velocity is $\dot p_{i\text{-CoM}}=J_{i\text{-CoM}}(q)\,\dot q$ with $J_{i\text{-CoM}}=\partial p_{i\text{-CoM}}/\partial q$. The kinetic and gravitational potential energies of the point masses are given as follows:
\begin{align}
\mathcal{T}&=\frac12\sum_{i=1}^{n}m_i\dot p_{i\text{-CoM}}^{\top}\dot p_{i\text{-CoM}}=\frac12\dot q^{\top}M(q)\,\dot q,\nonumber\\
\mathcal{U}_g&=\sum_{i=1}^{n}m_ig\,e_z^{\top}p_{i\text{-CoM}}(q),
\label{eq:energies}
\end{align}
where $M=\sum_i m_iJ_{i\text{-CoM}}^{\top}J_{i\text{-CoM}}$, $g$ is the gravitational acceleration, and $e_z$ is the upward unit vector. The Euler--Lagrange equation for the Lagrangian $\mathcal{L}=\mathcal{T}-\mathcal{U}_g$, with the elastic, dissipative, and pneumatic generalized forces, gives the dynamics as follows:
\begin{equation}
M(q)\ddot q+C(q,\dot q)\dot q+D\dot q+G(q)+K(q,P)\,q=WP,
\label{eq:EL}
\end{equation}
where $C$ follows from the Christoffel symbols of $M$ and $G=\partial\mathcal{U}_g/\partial q$. The elastic force $\tau_e=\partial\mathcal{U}_e/\partial q=K(q,P)\,q$, where $\mathcal{U}_e$ is the elastic energy of the bellows, and the pneumatic force $WP$ are derived from the segment geometry below, and the dissipative force $D\dot q$ follows from the Rayleigh dissipation function $\tfrac12\sum_i\big[d_b(\dot\theta_{x,i}^{2}+\dot\theta_{y,i}^{2})+d_\ell\Delta\dot L_i^{2}\big]$, so $D$ is block diagonal with the constant blocks $D_i=\mathrm{diag}(d_b,d_b,d_\ell)$.

\subsection{Direction- and Pressure-Dependent Stiffness}
\label{sec:model_stiffness}
For identical linear bellows of axial stiffness $k_a$, Eq.~\eqref{eq:fiber} gives the elastic energy $\mathcal{U}_{e,i}=\tfrac{k_a}{2}\sum_j(\ell_{i,j}-L_0)^{2}=\tfrac{3k_ar^{2}}{4}\theta_i^{2}+\tfrac{3k_a}{2}\Delta L_i^{2}$, i.e., the isotropic bending stiffness $k_b=\tfrac32k_ar^{2}$ and the axial stiffness $k_\ell=3k_a$. This constant law is the stiffness model of most PCC-based controllers~\cite{della2020model,katzschmann2019dynamic} and is our baseline. Bellows, however, respond differently to extension and compression, because their corrugations open in extension and close, and eventually touch, in compression. With the axial stiffness $k_a^{+}$ in extension and $k_a^{-}$ in compression, bending in the direction $\phi$ compresses the bellows with $\cos(\phi-\alpha_j)>0$ and extends the others by Eq.~\eqref{eq:fiber}, so the direction-dependent bending stiffness can be formulated as follows:
\begin{equation}
k_b(\phi)=r^{2}\sum_{j=1}^{3}\kappa_j(\phi)\cos^{2}(\phi-\alpha_j),
\label{eq:kb_asym}
\end{equation}
where $\kappa_j(\phi)$ is the axial stiffness of bellows $j$ for the bending direction $\phi$, given as follows:
\begin{equation}
\kappa_j(\phi)=\begin{cases}k_a^{-}, & \cos(\phi-\alpha_j)>0\ \ \text{(compressed)},\\ k_a^{+}, & \text{otherwise (extended)}.\end{cases}
\label{eq:kappa}
\end{equation}
Because the layout repeats every $2\pi/3$, the leading term of its Fourier series is the threefold law shown in Fig.~\ref{fig:model}(c), which can be formulated as follows:
\begin{equation}
k_b(\phi)\approx k_{b_0}+k_{bc}\cos3\phi+k_{bs}\sin3\phi.
\label{eq:kb_fourier}
\end{equation}
Besides, pressurization changes the geometry and wall tension of the corrugations, and under vacuum they fold and touch, so the stiffness also depends on the pressure. Both stiffness coefficients are therefore scaled with the sum of the chamber pressures of the segment, $\sigma_{c,i}=\sum_{j}P_{i,j}$, which gives the direction- and pressure-dependent bending stiffness $k_{b,i}(q_i,P_i)$ and the pressure-dependent axial stiffness $k_{\ell,i}(P_i)$ as follows:
\begin{align}
k_{b,i}(q_i,P_i)&=\big[k_{b_0}+k_{bc}\cos3\phi_i+k_{bs}\sin3\phi_i\big]\,e^{k_{b_1}\sigma_{c,i}},\nonumber\\
k_{\ell,i}(P_i)&=k_{\ell_0}\,e^{k_{\ell_1}\sigma_{c,i}}.
\label{eq:stiffness}
\end{align}
The exponential scaling is an empirical choice that stays positive for both pressure polarities. With $K_i=\mathrm{diag}(k_{b,i},k_{b,i},k_{\ell,i})$, the elastic force of segment $i$ is $\tau_{e,i}=K_i(q_i,P_i)\,q_i$, and $K=\mathrm{diag}(K_1,\dots,K_n)$ gives the elastic force $\tau_e=K(q,P)\,q$ in Eq.~\eqref{eq:EL}.

\subsection{Pneumatic Actuation}
\label{sec:model_actuation}
The chamber pressures $P_i=[P_{i,1},P_{i,2},P_{i,3}]^{\top}$ of segment~$i$ act through the local wrench $w_i=[m_{x,i},m_{y,i},f_{z,i}]^{\top}$. The bending moments $m_{x,i}$ and $m_{y,i}$ act on $\theta_{x,i}$ and $\theta_{y,i}$, and the axial force $f_{z,i}$ acts on $\Delta L_i$. As in~\cite{mei2023simultaneous}, the wrench is a linear map of the pressures with constant effective coefficients, $w_i=W_iP_i$. For three equally spaced bellows, the pressure-to-wrench map is given as follows:
\begin{equation}
W_i=\begin{bmatrix}
-\gamma_b r\cos\alpha_1 & -\gamma_b r\cos\alpha_2 & -\gamma_b r\cos\alpha_3\\
-\gamma_b r\sin\alpha_1 & -\gamma_b r\sin\alpha_2 & -\gamma_b r\sin\alpha_3\\
\gamma_\ell & \gamma_\ell & \gamma_\ell
\end{bmatrix},
\label{eq:W}
\end{equation}
where $\alpha_j=0,\ 2\pi/3,\ 4\pi/3$, and $\gamma_b$ and $\gamma_\ell$ are effective pressure-to-wrench coefficients, which are identified by experiments.

The controller commands $u=P^{\star}\in\mathbb{R}^{3n}$, whereas Eq.~\eqref{eq:EL} depends on the actual pressures $P$, which lag the commands. The actuation dynamics can be modeled as a first-order system~\cite{mei2023simultaneous}, which matches the overdamped pressure response of pneumatic soft actuators. With one closed-loop pressure response shared by all chambers, the pressure dynamics $f_{\mathrm{pneu}}$ of Eq.~\eqref{eq:memoryless} are given as follows:
\begin{equation}
\dot P=f_{\mathrm{pneu}}(P,u)=a_0P+a_1u,
\label{eq:pneu}
\end{equation}
where $\tau_p=-1/a_0$ is the time constant and $-a_1/a_0\approx1$ the steady-state gain.

\subsection{Configuration-Space Dynamic Model}
\label{sec:model_ss}
With $z=[q^{\top},\dot q^{\top},P^{\top}]^{\top}\in\mathbb{R}^{9n}$, the configuration-space dynamic model is formulated as follows:
\begin{equation}
\dot z=f(z,u)=\begin{bmatrix}\dot q\\ M^{-1}(q)\,\eta(q,\dot q,P)\\ a_0P+a_1u\end{bmatrix},
\label{eq:model}
\end{equation}
where $\eta=WP-C\dot q-D\dot q-G-K(q,P)\,q$ is the net generalized force of Eq.~\eqref{eq:lagrange}, and $W$, $K$, and $D$ are block diagonal. The input is bounded, $u\in\mathcal{U}=[u_{\min},u_{\max}]^{3n}$, and the measured output is $z_p=[p^{\top},\dot p^{\top},P^{\top}]^{\top}$, which the model predicts as $[h(q)^{\top},(J(q)\dot q)^{\top},P^{\top}]^{\top}$. Besides the geometry and masses $(L_0,r,m_i)$, the model has twelve parameters shared by all segments, namely $(\gamma_b,\gamma_\ell)$, $(a_0,a_1)$, $(k_{b_0},k_{b_1},k_{bc},k_{bs},k_{\ell_0},k_{\ell_1})$, and $(d_b,d_\ell)$, which Section~\ref{sec:sysid} identifies on a single segment.

\section{Configuration-Aware Task-Space Prediction}
\label{sec:prediction}
\begin{figure}[t]
\centering
\includegraphics[width=\columnwidth]{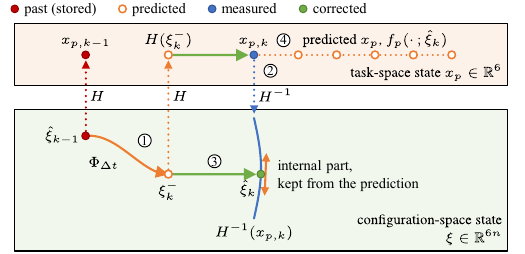}
\caption{Configuration estimation (steps~1--3) and configuration-aware task-space prediction (step~4) at sampling instant $k$.}
\label{fig:estimation}
\end{figure}

As shown in Fig.~\ref{fig:estimation}, the unmeasured configuration-space state $\xi=(q,\dot q)$ of the extended PCC model is predicted by its dynamics and corrected with the measured tip state, and the estimate $\hat\xi_k$ conditions the task-space prediction model.

\subsection{Dynamics-Based Configuration Prediction}
\label{sec:est_predict}
As shown in step~1 of Fig.~\ref{fig:estimation}, the configuration-space state at instant $k$ is first predicted from the estimate $\hat\xi_{k-1}=(\hat q_{k-1},\hat{\dot q}_{k-1})$, the measured pressures $P_{k-1}$, and the previous command $u_{k-1}$. The initial state is known, because each run starts with the arm at rest in the straight configuration, so $\hat\xi_0=(\hat q_0,\hat{\dot q}_0)=(0,0)$. With the flow $\Phi_{\Delta t}(z_0;u)=z(\Delta t)$, the state that the solution of Eq.~\eqref{eq:model} from $z(0)=z_0$ reaches after one control period $\Delta t$ under a constant input $u$, evaluated by numerical integration, the prediction is computed as follows:
\begin{equation}
\xi_k^{-}=(q_k^{-},\dot q_k^{-})
=\Pi_\xi\,\Phi_{\Delta t}
\big(\hat q_{k-1},\hat{\dot q}_{k-1},P_{k-1};u_{k-1}\big),
\label{eq:predict}
\end{equation}
where $\Pi_\xi$ extracts $(q,\dot q)$ from the full state. The prediction carries the internal configuration, which the tip measurements cannot determine, across sampling instants. The pressures are omitted from Fig.~\ref{fig:estimation} for clarity.

\subsection{Tip-Measurement-Based Configuration Correction}
\label{sec:est_correct}
As shown in step~2 of Fig.~\ref{fig:estimation}, the tip state $x_{p,k}=(p_k,\dot p_k)$ is then measured, and in step~3 it corrects the prediction toward the set $H^{-1}(x_{p,k})$ of configuration-space states whose tip state $H(\xi)=(h(q),J(q)\dot q)$ matches the measurement. Because velocities in the null space $\mathcal{N}(J(q))=\{\dot q:J(q)\dot q=0\}$ do not move the tip, the measurement determines only the components in its orthogonal complement, the range $\mathcal{R}(J^{\top})=\{J^{\top}v:v\in\mathbb{R}^{3}\}$, so the correction acts along $\mathcal{R}(J^{\top})$ and keeps the internal components of the prediction, which gives the corrected estimate as follows:
\begin{equation}
\begin{aligned}
\hat q_k&=\psi_q(p_k;q_k^{-}),\\
\hat{\dot q}_k&=\psi_v(\dot p_k;\hat q_k,\dot q_k^{-}),\\
\hat\xi_k&=(\hat q_k,\hat{\dot q}_k),
\end{aligned}
\label{eq:correct}
\end{equation}
where $\psi_q$ and $\psi_v$ are correction maps based on damped least-squares inverse kinematics for redundant manipulators.

For a tip position $p$ and a prior $\bar q$, $\psi_q(p;\bar q)=q^{(n_{\mathrm{it}})}$ is the configuration after a fixed number $n_{\mathrm{it}}$ of iterations, where the iterate $q^{(l)}$ starts from $q^{(0)}=\bar q$ and is updated as follows:
\begin{equation}
q^{(l+1)}=q^{(l)}+\alpha J_\lambda^{\dagger}\big(p-h(q^{(l)})\big)+\beta N_\lambda\big(\bar q-q^{(l)}\big),
\label{eq:psi_q}
\end{equation}
where the damped pseudoinverse $J_\lambda^{\dagger}$ and the approximate null-space projector $N_\lambda$, both evaluated at $q^{(l)}$, are given as follows:
\begin{equation}
\begin{aligned}
J_\lambda^{\dagger}(q)&=J^{\top}(q)\big(J(q)J^{\top}(q)+\lambda I_3\big)^{-1},\\
N_\lambda(q)&=I_{3n}-J_\lambda^{\dagger}(q)J(q),
\end{aligned}
\label{eq:dls}
\end{equation}
where $\lambda>0$ is the damping and $\alpha,\beta\in(0,1]$ are the step sizes. In Eq.~\eqref{eq:psi_q}, the term $\alpha J_\lambda^{\dagger}(p-h(q^{(l)}))$ reduces the tip error along $\mathcal{R}(J^{\top})$, and the term $\beta N_\lambda(\bar q-q^{(l)})$ relaxes the configuration toward the prior along the internal directions, which limits drift along the self-motion manifold. 

Once the configuration $q$ has been corrected using the measured tip position, we hold it fixed and use the measured tip velocity $\dot p$ to update the prior velocity $\dot{\bar q}$ according to
\begin{equation}
\psi_v(\dot p;q,\dot{\bar q})
=\dot{\bar q}
+J_\lambda^{\dagger}(q)
\big(\dot p-J(q)\dot{\bar q}\big).
\label{eq:psi_v}
\end{equation}

\subsection{Configuration-Conditioned Task-Space Prediction Model}
\label{sec:pred_model}
As shown in step~4 of Fig.~\ref{fig:estimation}, the corrected estimate $\hat\xi_k$ then conditions the task-space prediction. At a predicted tip state $(p,\dot p)$, the configuration and velocity that the tip acceleration $F$ of Eq.~\eqref{eq:pddot} requires are obtained by the correction maps with $\hat\xi_k$ as the prior, as follows:
\begin{equation}
\begin{aligned}
\tilde q&=\psi_q(p;\hat q_k),\\
\tilde{\dot q}&=\psi_v(\dot p;\tilde q,\hat{\dot q}_k),\\
\tilde\xi&=(\tilde q,\tilde{\dot q}).
\end{aligned}
\label{eq:closure_pred}
\end{equation}
They follow the predicted tip state and keep the internal part of the estimate, so the configuration-aware task-space model is formulated as follows:
\begin{equation}
\dot z_p=f_p(z_p,u;\hat\xi_k)=
\begin{bmatrix}
\dot p\\
F\big(\tilde q,\tilde{\dot q},P\big)\\
a_0P+a_1u
\end{bmatrix}.
\label{eq:cartesian_model}
\end{equation}
Its state $z_p\in\mathbb{R}^{6+3n}$ is measured, so the cost, the reference, and the task constraints are expressed directly in it, and $\hat\xi_k$ enters as a parameter fixed during each MPC optimization. Compared with the memoryless model of Eq.~\eqref{eq:gamma_ik}, the internal state comes from the dynamics-based estimate rather than from the tip state alone. Algorithm~\ref{alg:prediction} summarizes one sampling instant, the configuration estimation in lines~1--4 (steps~1--3) and the prediction over the $N$ stages of the horizon in the remaining lines (step~4), with each candidate input $u_j$ held constant over its stage. The model of Eq.~\eqref{eq:cartesian_model} is exact at the first stage of the horizon when the estimate is exact, and approximate over the horizon, because the correction maps keep the internal part at the prior $\hat\xi_k$ until the estimate is renewed.

\begin{algorithm}[t]
\caption{Configuration estimation and task-space prediction at instant $k$}
\label{alg:prediction}
\begin{algorithmic}[1]
\REQUIRE Measured state $z_{p,k}$, candidate inputs $u_0,\dots,u_{N-1}$, and stored $\hat\xi_{k-1}$, $P_{k-1}$, $u_{k-1}$
\ENSURE Corrected estimate $\hat\xi_k$ and predicted states $z_{p,1},\dots,z_{p,N}$
\STATE $\xi_k^{-}=(q_k^{-},\dot q_k^{-})\gets\Pi_\xi\Phi_{\Delta t}
(\hat\xi_{k-1},P_{k-1};u_{k-1})$ by Eq.~\eqref{eq:predict}
\hspace*{\fill}$\triangleright$ step 1
\STATE Obtain $z_{p,k}=(p_k,\dot p_k,P_k)$
\COMMENT{step 2}
\STATE $\hat q_k\gets\psi_q(p_k;q_k^{-})$ by Eq.~\eqref{eq:psi_q}
\COMMENT{step 3}
\STATE $\hat{\dot q}_k\gets\psi_v(\dot p_k;\hat q_k,\dot q_k^{-})$ by Eq.~\eqref{eq:psi_v}
\STATE $z_{p,0}\gets z_{p,k}$
\COMMENT{step 4}
\FOR{$j=0,\dots,N-1$}
\STATE $\tilde q_j\gets\psi_q(p_j;\hat q_k)$ by Eq.~\eqref{eq:psi_q}
\STATE $\tilde{\dot q}_j\gets
\psi_v(\dot p_j;\tilde q_j,\hat{\dot q}_k)$ by Eq.~\eqref{eq:psi_v}
\STATE $\ddot p_j\gets
F(\tilde q_j,\tilde{\dot q}_j,P_j)$ by Eq.~\eqref{eq:pddot}
\STATE $\dot P_j\gets a_0P_j+a_1u_j$ by Eq.~\eqref{eq:pneu}
\STATE Integrate Eq.~\eqref{eq:cartesian_model} over one stage with input $u_j$ to obtain $z_{p,j+1}$
\ENDFOR
\STATE Store $\hat\xi_k=(\hat q_k,\hat{\dot q}_k)$ and $P_k$ for instant $k+1$
\end{algorithmic}
\end{algorithm}

\section{Task-Space Model Predictive Control}
\label{sec:control}
\begin{figure*}[t]
\centering
\includegraphics[width=\textwidth]{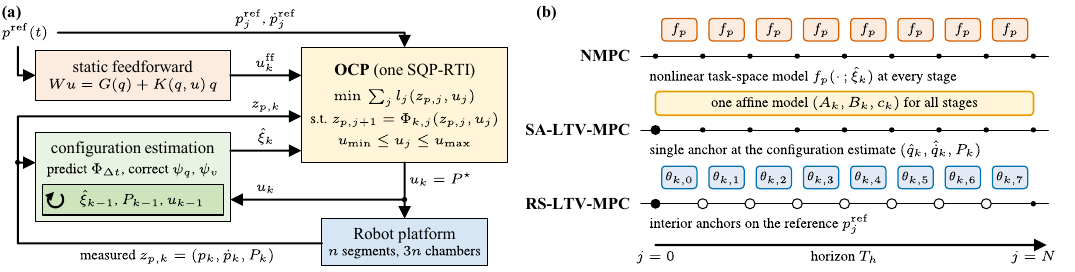}
\caption{Task-space MPC. (a) Closed loop. The configuration estimation (lines 1--4 of Algorithm~\ref{alg:prediction}) updates $\hat\xi_k$ from the measurement and its memory, and one real-time iteration of sequential quadratic programming (SQP-RTI) on the OCP, regularized by the static feedforward, gives the pressure command $u_k=P^{\star}$. (b) Prediction models over the horizon. NMPC integrates Eq.~\eqref{eq:cartesian_model} at every stage, SA-LTV-MPC uses one affine model around the current configuration estimate, and RS-LTV-MPC uses one affine model per stage, anchored on the reference.}
\label{fig:control}
\end{figure*}

We develop three task-space MPCs that share the closed loop of Fig.~\ref{fig:control}(a) and differ only in the prediction model used over the horizon, as Fig.~\ref{fig:control}(b) shows.

\subsection{Optimal Control Problem}
\label{sec:control_ocp}
At instant $k$, with the horizon $T_h$ divided into $N$ stages of length $\Delta t_h=T_h/N$, every controller solves the optimal control problem (OCP) formulated as follows:
\begin{align}
\min_{\{z_{p,j}\},\{u_j\}}\;&\sum_{j=0}^{N-1}l_j(z_{p,j},u_j)+l_N(z_{p,N})\nonumber\\
\text{s.t.}\;& z_{p,0}=z_{p,k},\quad z_{p,j+1}=\Phi_{k,j}(z_{p,j},u_j),\nonumber\\
& u_{\min}\le u_j\le u_{\max},\qquad j=0,\dots,N-1.
\label{eq:ocp}
\end{align}
The stage and terminal costs are defined as follows:
\begin{align}
l_j&=\lVert p_j-p^{\mathrm{ref}}_j\rVert_{Q_p}^{2}+\lVert\dot p_j-\dot p^{\mathrm{ref}}_j\rVert_{Q_v}^{2}\nonumber\\
&\quad+\lVert u_j-u^{\mathrm{ff}}_k\rVert_{R_u}^{2}+\lVert u_j-u_{k-1}\rVert_{R_\Delta}^{2},\nonumber\\
l_N&=\lVert p_N-p^{\mathrm{ref}}_N\rVert_{Q_{p,N}}^{2}+\lVert\dot p_N-\dot p^{\mathrm{ref}}_N\rVert_{Q_{v,N}}^{2},
\label{eq:cost}
\end{align}
where $p^{\mathrm{ref}}_j=p^{\mathrm{ref}}(t_k+j\Delta t_h)$, and $\Phi_{k,j}$ is the prediction model of the respective controller, discretized over stage $j$. Besides the tracking error, the cost penalizes the deviations of the input from the static feedforward $u^{\mathrm{ff}}_k$, which regularizes the input redundancy, and from the previous command $u_{k-1}$, which suppresses chattering. Only the first input $u_0$ is applied, as the command $u_k$.

\subsection{Static Feedforward}
\label{sec:control_ff}
For $n\ge2$, infinitely many pressure patterns hold the tip at a given point. At a static equilibrium, $\dot q=\ddot q=0$ and $P=u$, so Eq.~\eqref{eq:model} reduces to $Wu=G(q)+K(q,u)\,q$, and the feedforward selects the configuration and pressures that hold the tip at $p^{\mathrm{ref}}$ as follows:
\begin{align}
(q^{\mathrm{ff}},u^{\mathrm{ff}})=\arg\min_{q,u}\;&\frac12\lVert u\rVert^{2}+\frac{w_{\mathrm{bal}}}{n}\sum_{i=1}^{n}\big(E_i(u)-\bar E(u)\big)^{2}\nonumber\\
\text{s.t.}\;& h(q)=p^{\mathrm{ref}},\quad Wu=G(q)+K(q,u)\,q,\nonumber\\
& q\in\mathcal{Q},\quad u\in\mathcal{U},
\label{eq:ff}
\end{align}
where $\mathcal{Q}$ bounds $q$. The first term minimizes the pressure effort. The second, weighted by $w_{\mathrm{bal}}\ge0$, penalizes the spread of the effort $E_i(u)$ of segment $i$, a smoothed $\ell_1$ norm of its pressures, around the mean $\bar E(u)$, so that all segments contribute to the motion and share the load, which avoids concentrating the fatigue of the bellows in one segment. Since the tip and equilibrium constraints are hard, the cost only selects among admissible solutions. For $n=1$, $q^{\mathrm{ff}}$ follows from the closed-form inverse kinematics and $u^{\mathrm{ff}}$ from the equilibrium. For $n\ge2$, Eq.~\eqref{eq:ff} is solved by sequential quadratic programming, warm-started from the previous solution. The static feedforward provides the equilibrium pressure commands for $p^{\mathrm{ref}}$ and is used as the open-loop baseline (FF) in the experiments.

\subsection{Nonlinear MPC}
\label{sec:control_nmpc}
The NMPC uses the configuration-aware model of Eq.~\eqref{eq:cartesian_model} without approximation, as shown in lines 5--12 of Algorithm~\ref{alg:prediction}, so its prediction model over stage $j$ is formulated as follows:
\begin{equation}
\Phi_{k,j}(z_{p,j},u_j)=z_{p,j}+\int_{0}^{\Delta t_h}f_p\big(z_p(\tau),u_j;\hat\xi_k\big)\,\mathrm{d}\tau,
\label{eq:nmpc}
\end{equation}
where $z_p(\tau)$ is the solution of Eq.~\eqref{eq:cartesian_model} from $z_p(0)=z_{p,j}$ with the input $u_j$ held constant. The NMPC thus predicts with the high-fidelity nonlinear model, without linearization, at every stage of the horizon, as shown in the top row of Fig.~\ref{fig:control}(b).

\subsection{Single-Anchor LTV-MPC}
\label{sec:control_sa}
The correction maps in the right-hand side of Eq.~\eqref{eq:nmpc} make the NMPC strongly nonlinear, so its computational cost grows quickly with the number of segments $n$. SA-LTV-MPC therefore adopts successive linearization~\cite{zhakatayev2017successive} and replaces Eq.~\eqref{eq:cartesian_model} by one affine model, computed at every control step around the anchor $(\bar q,\dot{\bar q},\bar P)$ with $\bar q=\hat q_k$, $\dot{\bar q}=\hat{\dot q}_k$, and $\bar P=P_k$, i.e., at the configuration estimate $\hat\xi_k$ and the measured pressure, and uses it for the whole horizon, as shown in the middle row of Fig.~\ref{fig:control}(b). With $\bar J=J(\bar q)$, its damped pseudoinverse ${\bar J^{\dagger}=\bar J^{\top}(\bar J\bar J^{\top}+\lambda_{\mathrm{lin}}I_3)^{-1}}$ for a damping $\lambda_{\mathrm{lin}}>0$ set separately from $\lambda$, and $\bar N=I-\bar J^{\dagger}\bar J$, the correction maps are linearized as follows:
\begin{equation}
q\approx\bar q+\bar J^{\dagger}\big(p-h(\bar q)\big),\qquad
\dot q\approx\bar J^{\dagger}\dot p+\bar N\dot{\bar q}.
\label{eq:local_closure}
\end{equation}
These linearizations are exact at the anchor state $\bar x_p=[h(\bar q)^{\top},(\bar J\dot{\bar q})^{\top}]^{\top}$.

The exact sensitivity of the joint acceleration $a=M^{-1}(q)\eta$ to $q$ contains $(\partial M^{-1}/\partial q)\eta$, which requires the tensor $\partial M/\partial q$. To reduce the online linearization cost and keep the model compact, we freeze the inertia at the anchor, $\bar M=M(\bar q)$, and refresh it with every anchor. The neglected term is proportional to $\eta$ and vanishes at a static equilibrium, so the approximation is exact to first order at an equilibrium anchor. Away from equilibria, it also acts as a regularization that keeps the affine model well behaved. The corresponding first-order joint-acceleration model is formulated as follows:
\begin{equation}
\ddot q\approx\bar a+\bar A_q(q-\bar q)+\bar A_{\dot q}(\dot q-\dot{\bar q})+\bar B_P(P-\bar P),
\label{eq:qddot_lin}
\end{equation}
where $\bar a=\bar M^{-1}\eta(\bar q,\dot{\bar q},\bar P)$ is the anchor acceleration. The frozen sensitivities are given as follows:
\begin{equation}
\begin{gathered}
\bar A_q=\bar M^{-1}\left.\frac{\partial\eta}{\partial q}\right|_{(\bar q,\dot{\bar q},\bar P)},\qquad
\bar A_{\dot q}=\bar M^{-1}\left.\frac{\partial\eta}{\partial\dot q}\right|_{(\bar q,\dot{\bar q},\bar P)},\\
\bar B_P=\bar M^{-1}\bigg(W-\left.\frac{\partial(K q)}{\partial P}\right|_{(\bar q,\bar P)}\bigg).
\end{gathered}
\label{eq:frozen}
\end{equation}
Substituting Eqs.~\eqref{eq:local_closure} and~\eqref{eq:qddot_lin} into Eq.~\eqref{eq:pddot_chain} and linearizing $\dot J\dot q$ around $\bar x_p$ gives the affine model of the tip acceleration as follows:
\begin{equation}
\begin{aligned}
\ddot p&\approx A_kx_p+B_kP+c_k,\\
\text{with}\quad A_k&=\bar J\big(\bar A_qS_p+\bar A_{\dot q}S_v\big)+\bar A_J,\\
B_k&=\bar J\bar B_P,\\
c_k&=\bar J\bar a+\bar r_J-A_k\bar x_p-B_k\bar P,
\end{aligned}
\label{eq:affine_tip}
\end{equation}
where the matrices ${S_p=[\bar J^{\dagger},0]}$ and ${S_v=[0,\bar J^{\dagger}]}$ map $x_p$ to joint perturbations, ${\bar r_J=\dot J(\bar q,\dot{\bar q})\dot{\bar q}}$, and $\bar A_J$ is the Jacobian of $\dot J\dot q$ with respect to $x_p$ through Eq.~\eqref{eq:local_closure}. The derivation is given in the Appendix. With Eq.~\eqref{eq:pneu}, the prediction model is formulated as follows:
\begin{equation}
\dot z_p=\begin{bmatrix}0 & I_3 & 0\\ A_{k,p} & A_{k,v} & B_k\\ 0 & 0 & a_0I_{3n}\end{bmatrix}z_p+\begin{bmatrix}0\\0\\ a_1I_{3n}\end{bmatrix}u+\begin{bmatrix}0\\ c_k\\ 0\end{bmatrix},
\label{eq:ltv_ss}
\end{equation}
where $A_k=[A_{k,p},A_{k,v}]$. This model serves every stage of one solve and is re-approximated at every control step. Here, $B_k$ maps the pressure state $P$ to the tip acceleration, so the command $u=P^{\star}$ does not appear in Eq.~\eqref{eq:affine_tip} and enters only through the pressure lag.

\subsection{Reference-Scheduled LTV-MPC}
\label{sec:control_rs}
SA-LTV-MPC evaluates the input gain $B_k$ only at the current configuration and uses it for the entire horizon. Because this gain changes with the bending of the arm, the single affine model can mispredict the tip response at later stages, notably on strongly curved paths. RS-LTV-MPC trades computation for prediction accuracy. As shown in the bottom row of Fig.~\ref{fig:control}(b), it builds one affine model ${\theta_{k,j}=(A_{k,j},B_{k,j},c_{k,j})}$ per stage by the same construction and keeps the anchor of SA-LTV-MPC for stage~$0$, so each control step requires ${N-1}$ additional linearizations. Similar to \mbox{LTV-MPC} for trajectory stabilization~\cite{kessler2026design}, the interior stages are linearized along the reference, at the anchors shown as open circles, as follows:
\begin{equation}
\begin{gathered}
\bar q_j=\psi_q\big(p^{\mathrm{ref}}_j;\bar q_{j-1}\big),\qquad
\dot{\bar q}_j=\psi_v\big(\dot p^{\mathrm{ref}}_j;\bar q_j,\dot{\bar q}_{j-1}\big),\\
\bar P_j=u^{\mathrm{ff}}_k,\qquad j=1,\dots,N-1.
\end{gathered}
\label{eq:rs_anchor}
\end{equation}

\section{Experimental Validation}
\label{sec:platform}
This section describes the experimental platform and the identification of the extended PCC model on a single segment, whose parameters are then used unchanged for the multi-segment arms, and reports the hardware experiments with one to three segments and three manipulation demonstrations.

\begin{figure}[t]
\centering
\includegraphics[width=\columnwidth]{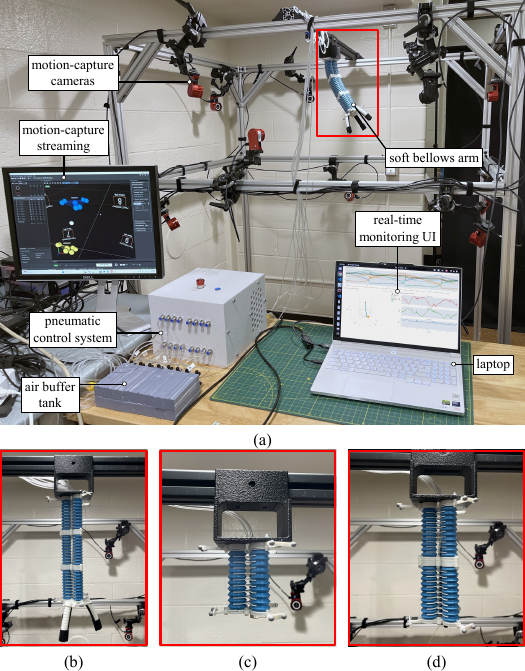}
\caption{Experimental setup: (a) testbed with the three-segment arm and gripper outlined in red; (b) close-up of the three-segment arm; (c), (d) one- and two-segment arms.}
\label{fig:setup}
\end{figure}

\subsection{Experimental Platform}
\label{sec:exp_setup}
As shown in Fig.~\ref{fig:setup}, the soft bellows arm, assembled from one to three segments, hangs from a fixed base inside a frame that carries the motion-capture cameras. The chambers of the arm are regulated independently by the pneumatic control system shown in Fig.~\ref{fig:setup}(a), an existing bipolar-pressure pneumatic system~\cite{mei2026bipneu}. Each channel employs two cascaded on/off solenoid valves (VQ110U, SMC) connected to a shared compressor and vacuum pump. The first valve selects the pressure polarity, while the second regulates airflow through pulse-width modulation (PWM).  A Raspberry Pi 4B reads analog pressure sensors (MPXHZ6400A, NXP) at 60~Hz and communicates with the host computer via ROS~2. It runs a dual-mode sliding-mode pressure controller over $u\in[-90,200]$~kPa, with a steady-state error below 1.5~kPa~\cite{mei2026bipneu}. Finite flow rates and deformation-dependent chamber volumes make the pressures lag their commands by several hundred milliseconds, which Eq.~\eqref{eq:pneu} captures. Marker sets on the base and the tip are tracked by an OptiTrack motion-capture system at 120~Hz, whose software streams their poses to the host computer, and the tip velocity is obtained from these samples as a finite-difference slope. The host computer is a laptop with an Intel Core Ultra~9 275HX processor, on which the controller runs at $1/\Delta t=50$~Hz under ROS~2. The gripper in Fig.~\ref{fig:setup}(a) is mounted only for the demonstrations, and the tracking experiments with the three-segment arm are conducted without it.

\subsection{Single-Segment System Identification}
\label{sec:sysid}
The MPCs use the extended PCC model in Eq.~\eqref{eq:model} for prediction. We identify its twelve dynamic parameters in three stages using a single segment, whose configuration is uniquely determined by its tip position over the tested range. Supplementary Video~1 shows the blocked-force tests of Stage~1 and the recording of the step responses used in Stages~2 and~3.

\begin{figure}[t]
\centering
\includegraphics[width=\columnwidth]{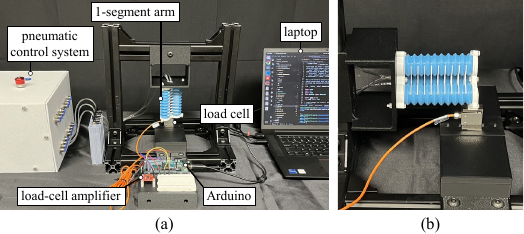}
\caption{Single-segment blocked-force tests for (a) axial loading and (b) bending.}
\label{fig:sysid_platforms}
\end{figure}

\subsubsection{Stage 1---Actuation Gain Identification}
We identify the axial and bending actuation gains $(\gamma_\ell,\gamma_b)$ from the blocked-force tests in Fig.~\ref{fig:sysid_platforms}. A fixture constrains the segment, and a load cell (DYLY106, CALT) measures the reaction force at 27 gauge pressure levels $P_m$ from $-60$ to $200$~kPa. As shown in Fig.~\ref{fig:sysid_platforms}(a), the axial test holds the segment straight at a fixed length while all three bellows receive the same pressure command $P_m$, giving the modeled axial force $F_z=3\gamma_\ell P_m$. In the bending test, as shown in Fig.~\ref{fig:sysid_platforms}(b), the segment is clamped horizontally at its base, and only bellows~1 is commanded to $P_m$. The transverse tip reaction $F_\perp$ balances the actuation moment about the base, giving $L_0F_\perp=\gamma_b rP_m$.

\begin{figure}[t]
\centering
\includegraphics[width=\columnwidth]{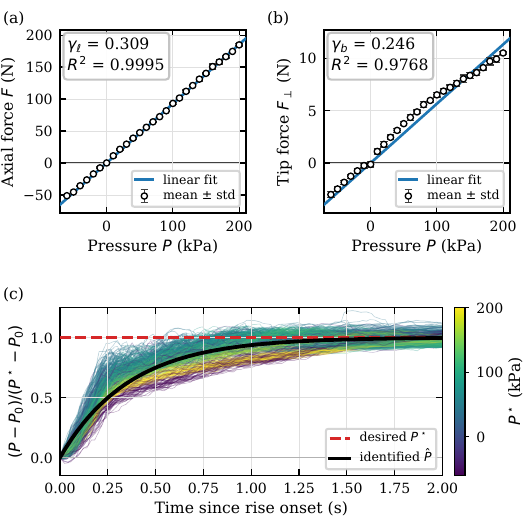}
\caption{Identification of the actuation gains and pressure dynamics.
(a) Axial and (b) bending blocked-force measurements with their linear fits.
(c) Normalized pressure responses to steps from 0~kPa and the identified first-order response.}
\label{fig:sysid_gains}
\end{figure}

At each pressure level, we average the measured forces across repeated trials to obtain $\bar F_{z,m}$ and $\bar F_{\perp,m}$. The least-squares estimates are
\begin{equation}
\begin{aligned}
\hat{\gamma}_\ell
&=\arg\min_{\gamma_\ell}\sum_m
  \bigl(\bar F_{z,m}-3\gamma_\ell P_m\bigr)^2,\\
\hat{\gamma}_b
&=\arg\min_{\gamma_b}\sum_m
  \bigl(L_0\bar F_{\perp,m}-\gamma_b rP_m\bigr)^2.
\end{aligned}
\label{eq:stage1}
\end{equation}
The fits in Fig.~\ref{fig:sysid_gains}(a) and (b) give
$\hat{\gamma}_\ell=309$~mm$^2$ with $R^2=0.9995$ and
$\hat{\gamma}_b=246$~mm$^2$ with $R^2=0.977$.

\subsubsection{Stage 2---Pressure Dynamics Identification}
We identify the pressure dynamics coefficients $(a_0,a_1)$ from a step-response dataset shared with Stage~3. The pressure command for each chamber takes one of nine gauge pressure levels between $-90$ and $200$~kPa. We apply each of the 729 command combinations as a step from rest and hold it for approximately 6~s. We record the base and tip marker positions and the chamber pressures at approximately 50~Hz.

We impose $a_1=-a_0$ in Eq.~\eqref{eq:pneu} so that the modeled steady-state pressure equals the command. With the command $P_k^\star$ held constant over the sampling interval $T_s$, the exact one-step pressure prediction is
\begin{equation}
\hat P_{k+1}(\rho)=\rho P_k+(1-\rho)P_k^\star,
\qquad \rho=e^{a_0T_s}.
\end{equation}
The prediction is affine in $\rho$, which we estimate by scalar linear least squares,
\begin{equation}
\hat\rho=\arg\min_{\rho}\sum_k
\bigl\lVert P_{k+1}-\hat P_{k+1}(\rho)\bigr\rVert^2.
\label{eq:stage2}
\end{equation}
We recover the continuous-time coefficients as
$\hat a_0=\ln(\hat\rho)/T_s$ and $\hat a_1=-\hat a_0$,
then use them to discretize the pressure model at the MPC sampling interval.
Fig.~\ref{fig:sysid_gains}(c) compares the identified response with the
normalized pressure transients for steps from 0~kPa. The fitted time
constant is $\tau_p=-1/\hat a_0=0.362$~s.

\subsubsection{Stage 3---Stiffness and Damping Identification}
We estimate the stiffness parameters
$\vartheta_K=[k_{b_0},k_{b_1},k_{bc},k_{bs},k_{\ell_0},k_{\ell_1}]^{\top}$
from settled tip positions and the damping coefficients
$\vartheta_D=[d_b,d_\ell]^{\top}$ from the reconstructed segment motion.
For each hold in the set $\mathcal{H}$ of 665 settled holds, we solve the
static equilibrium at the measured chamber pressures and compare the
resulting tip position with the measurement. The stiffness fit uses
only equilibrium data and requires no configuration derivatives.
We identify $\vartheta_K$ by minimizing the tip position error as follows:
\begin{equation}
\hat{\vartheta}_K
=\arg\min_{\vartheta_K}\sum_{k\in\mathcal{H}}
\bigl\lVert p_k-h\bigl(\hat q_k(\vartheta_K)\bigr)\bigr\rVert^2,
\label{eq:outerror}
\end{equation}
where $\hat q_k(\vartheta_K)$ satisfies
$K(\hat q_k,P_k;\vartheta_K)\hat q_k+G(\hat q_k)=WP_k$.

Because the damping force vanishes at equilibrium, we fit $\vartheta_D$
to the dynamic force balance in Eq.~\eqref{eq:EL}, with stiffness fixed
at $\hat{\vartheta}_K$. We reconstruct $q_k$ from the measured tip
position relative to the base using the closed-form inverse of the
single-segment kinematics in Eq.~\eqref{eq:Ti} and compute $\dot q_k$
and $\ddot q_k$ by central differences. The least-squares fit uses all
reconstructed samples from the pressure steps, returns to rest, and holds,
\begin{equation}
\hat{\vartheta}_D
=\arg\min_{\vartheta_D}\sum_k
\bigl\lVert y_k-D(\vartheta_D)\dot q_k\bigr\rVert^2,
\label{eq:eqerror}
\end{equation}
where $y_k$ is the generalized force remaining after accounting for
inertia, Coriolis and centrifugal effects, gravity, and stiffness,
\begin{equation*}
\begin{aligned}
y_k={}&WP_k-M(q_k)\ddot q_k-C(q_k,\dot q_k)\dot q_k\\
      &-G(q_k)-K(q_k,P_k;\hat{\vartheta}_K)q_k.
\end{aligned}
\end{equation*}

We apply the same procedure to the constant-stiffness baseline with
$k_{b_1}=k_{bc}=k_{bs}=k_{\ell_1}=0$. The resulting estimates are
$k_{b_0}=1.14$~N\,m/rad, $k_{\ell_0}=6.66\times10^{3}$~N/m,
$d_b=0.216$~N\,m\,s/rad, and $d_\ell=1.08\times10^{3}$~N\,s/m.

\begin{figure}[t]
\centering
\includegraphics[width=\columnwidth]{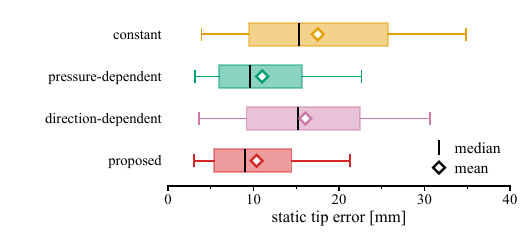}
\caption{Static tip position errors for four stiffness laws across
665 settled holds. The distributions are summarized by the median,
quartiles, 5th and 95th percentiles, and mean.}
\label{fig:sysid_stiffness}
\end{figure}

Fig.~\ref{fig:sysid_stiffness} compares the four stiffness laws on the
665 settled holds used for fitting. The full law yields a mean static tip
position error of 10.4~mm, a 41\% reduction from the 17.5~mm error of the
constant-stiffness baseline. The mean errors for the laws with pressure
dependence alone and direction dependence alone are 11.0~mm and 16.1~mm,
respectively. Table~\ref{tab:params} summarizes the single-segment model
parameters, which we use directly in the two- and three-segment models.

\begin{table}[t]
\centering
\caption{Single-Segment Model Parameters}
\label{tab:params}
\renewcommand{\arraystretch}{1.04}
\setlength{\tabcolsep}{3.5pt}
\footnotesize
\begin{tabular}{@{}llll@{}}
\toprule
Group & Parameter & Value & Unit\\
\midrule
Geometry & $L_0$, $r$, $m_i$ & 87, 20, 50 & mm, mm, g\\
Actuation & $\gamma_b$, $\gamma_\ell$ & 246, 309 & mm$^2$\\
Pneumatics & $a_0$, $a_1$ & $-2.76$, $2.76$ & s$^{-1}$\\
Bending stiffness & $k_{b_0}$, $k_{bc}$, $k_{bs}$ &
  $0.604$, $-0.115$, $-0.0108$ & N\,m/rad\\
 & $k_{b_1}$ & $4.16\times10^{-3}$ & kPa$^{-1}$\\
Axial stiffness & $k_{\ell_0}$ & $3.04\times10^{3}$ & N/m\\
 & $k_{\ell_1}$ & $3.61\times10^{-3}$ & kPa$^{-1}$\\
Damping & $d_b$ & $0.219$ & N\,m\,s/rad\\
 & $d_\ell$ & $1.44\times10^{3}$ & N\,s/m\\
\bottomrule
\end{tabular}
\end{table}

\subsection{MPC Setup and Evaluation Protocol}
\label{sec:exp_mpc}
The three MPCs run at the control period $\Delta t=20$~ms with a horizon of $T_h=1$~s and $N=10$ stages. The weights in Eq.~\eqref{eq:cost} of the three MPCs for each segment count are listed in Table~\ref{tab:mpc_setup}. The weights were selected for each segment count by a grid search on the hardware to obtain the best tracking performance. As illustrated in Fig.~\ref{fig:control}(a), at every control step, the configuration estimate is updated, the feedforward in Eq.~\eqref{eq:ff} is computed at $p^{\mathrm{ref}}(t_k)$, and one real-time iteration of sequential quadratic programming (SQP-RTI) is performed on Eq.~\eqref{eq:ocp}. These steps run asynchronously, as the 50-Hz loop updates the estimate and applies the newest command, whereas a solver thread computes the feedforward and the SQP-RTI from the latest state, and the previous command is held while a solve takes longer than $\Delta t$. The controllers are implemented in Python, with the model, the correction maps, the linearization, and the feedforward formulated in CasADi~\cite{andersson2019casadi} and compiled into C code, and the OCP is solved by acados~\cite{verschueren2022acados} with a Gauss--Newton Hessian, implicit Gauss--Legendre integrators, and the quadratic program (QP) solver HPIPM. The correction maps of Eqs.~\eqref{eq:psi_q} and~\eqref{eq:psi_v} use $n_{\mathrm{it}}=3$ iterations with $\alpha=0.8$ and $\beta=0.3$. 

\begin{table}[t]
\centering
\caption{MPC Weights}
\label{tab:mpc_setup}
\renewcommand{\arraystretch}{1.0}
\setlength{\tabcolsep}{2.4pt}
\footnotesize
\begin{tabular}{@{}l ccc ccc ccc@{}}
\toprule
 & \multicolumn{3}{c}{$n=1$} & \multicolumn{3}{c}{$n=2$} & \multicolumn{3}{c}{$n=3$}\\
\cmidrule(lr){2-4}\cmidrule(lr){5-7}\cmidrule(l){8-10}
Controller & $Q_p$ & $R_u$ & $R_\Delta$ & $Q_p$ & $R_u$ & $R_\Delta$ & $Q_p$ & $R_u$ & $R_\Delta$\\
\midrule
NMPC & $2\times10^{6}$ & 0.2 & 1 & $5\times10^{5}$ & 0.3 & 0.3 & $5\times10^{5}$ & 0.3 & 0.3\\
SA-LTV-MPC & $5\times10^{6}$ & 0.2 & 2 & $5\times10^{5}$ & 1 & 3 & $5\times10^{6}$ & 1 & 3\\
RS-LTV-MPC & $5\times10^{6}$ & 0.2 & 2 & $5\times10^{5}$ & 1 & 3 & $2\times10^{6}$ & 1 & 3\\
\midrule
Other weights & \multicolumn{9}{l@{}}{$Q_v=10^{4}$, $Q_{p,N}=10^{5}$, $Q_{v,N}=5\times10^{3}$}\\
\bottomrule
\end{tabular}
\end{table}

We compare the three MPCs with the feedforward-only baseline (FF) on four closed horizontal paths: a circle, a lemniscate, a Pacman-shaped path formed by removing a $55^{\circ}$ wedge from a circle, and a five-pointed star. The reference paths are scaled to a radius of 23~mm for $n=1$ to 120--160~mm for $n=3$ and run for $1.5T$ from rest at the reference periods $T\in\{20,30,50\}$~s, and the MPCs are compared with FF. Each run is evaluated by the RMSE of the tip error $e=\lVert p-p^{\mathrm{ref}}\rVert$ over the whole run from rest, as listed in Table~\ref{tab:runs}, and its lag by the tracking delay $\tau$ of a time-delayed, scaled, and translated reference $p(t)\approx c+s\left(p^{\mathrm{ref}}(t-\tau)-\bar p^{\mathrm{ref}}\right)$ fitted to the final lap, with path scale $s$, offset $c$, and mean reference position $\bar p^{\mathrm{ref}}$.

\begin{table*}[t]
\centering
\caption{Hardware Tracking RMSE [mm] of Every Run and Computation Time with the Proposed Model}
\label{tab:runs}
\renewcommand{\arraystretch}{0.98}
\setlength{\tabcolsep}{3.6pt}
\footnotesize
\begin{tabular}{@{}cl rrr rrr rrr rrr r r r@{}}
\toprule
 & & \multicolumn{3}{c}{Circle} & \multicolumn{3}{c}{Lemniscate} & \multicolumn{3}{c}{Pacman} & \multicolumn{3}{c}{Star} & & & \\
\cmidrule(lr){3-5}\cmidrule(lr){6-8}\cmidrule(lr){9-11}\cmidrule(lr){12-14}
$n$ & Controller & $T=20$ & 30 & 50 & $T=20$ & 30 & 50 & $T=20$ & 30 & 50 & $T=20$ & 30 & 50 & Mean & vs.\ FF & Update [ms]\\
\midrule
\multirow{4}{*}{1} & FF & 8.5 & 7.1 & 6.7 & 8.6 & 7.2 & 6.3 & 8.6 & 7.1 & 6.9 & 8.2 & 7.1 & 6.1 & 7.4 & -- & 0.4\\
 & NMPC & \textbf{5.7} & \textbf{4.6} & \textbf{4.3} & 7.3 & 6.7 & 4.7 & \textbf{5.1} & \textbf{4.4} & \textbf{4.2} & 6.2 & \textbf{5.5} & \textbf{4.6} & 5.3 & $-$28\% & 12.2\\
 & SA-LTV-MPC & \textbf{5.7} & 5.8 & 5.1 & \textbf{6.0} & 5.7 & 5.4 & 5.3 & 5.6 & 5.7 & \textbf{5.5} & 5.6 & 5.8 & 5.6 & $-$24\% & \textbf{1.4}\\
 & RS-LTV-MPC & 5.8 & 5.3 & 4.9 & \textbf{6.0} & \textbf{5.2} & \textbf{4.6} & 5.3 & 4.5 & 4.7 & 5.8 & \textbf{5.5} & 5.2 & \textbf{5.2} & \textbf{$-$29\%} & 2.5\\
\midrule
\multirow{4}{*}{2} & FF & 23.5 & 18.3 & \textbf{15.5} & 15.9 & 12.7 & 10.2 & 21.1 & 17.1 & \textbf{13.3} & 23.1 & 18.0 & 14.0 & 16.9 & -- & 4.3\\
 & NMPC & 22.0 & 18.6 & 17.0 & 23.1 & 19.3 & 12.3 & 37.5 & 20.7 & 17.6 & 24.8 & 20.8 & 18.3 & 21.0 & $+$24\% & 335\\
 & SA-LTV-MPC & \textbf{21.2} & \textbf{18.2} & 16.6 & \textbf{14.0} & 10.8 & 10.6 & \textbf{18.4} & \textbf{16.3} & 13.7 & \textbf{18.7} & 15.5 & 12.7 & 15.6 & $-$8\% & \textbf{7.1}\\
 & RS-LTV-MPC & 21.5 & 19.3 & 15.7 & \textbf{14.0} & \textbf{10.5} & \textbf{8.3} & 18.7 & 16.5 & 13.5 & 18.8 & \textbf{14.1} & \textbf{12.3} & \textbf{15.3} & \textbf{$-$10\%} & 18.3\\
\midrule
\multirow{4}{*}{3} & FF & 55.5 & 43.1 & 34.5 & 40.0 & 30.0 & 22.5 & 52.0 & 38.9 & 28.5 & 39.2 & 31.5 & 25.7 & 36.8 & -- & 15.4\\
 & NMPC & 91.3 & 65.1 & 45.0 & 74.5 & 54.9 & 42.2 & 90.4 & 79.2 & 45.9 & 62.3 & 45.7 & 35.6 & 61.0 & $+$66\% & 551\\
 & SA-LTV-MPC & \textbf{41.4} & \textbf{33.7} & \textbf{26.0} & \textbf{31.2} & \textbf{25.8} & \textbf{20.3} & \textbf{36.2} & \textbf{30.6} & \textbf{23.4} & \textbf{30.1} & \textbf{22.7} & \textbf{20.9} & \textbf{28.5} & \textbf{$-$22\%} & \textbf{19.9}\\
 & RS-LTV-MPC & 43.6 & 35.3 & 30.1 & 34.9 & 28.2 & 22.3 & 39.8 & 31.6 & 25.6 & 32.5 & 25.6 & 23.2 & 31.1 & $-$16\% & 37.8\\
\bottomrule
\end{tabular}

\vspace{2pt}
\parbox{\textwidth}{\footnotesize Best per run, best mean and change per $n$, and fastest MPC per $n$ in bold.}
\end{table*}

\begin{table}[t]
\centering
\caption{Ablation Study}
\label{tab:accuracy}
\renewcommand{\arraystretch}{0.98}
\setlength{\tabcolsep}{4pt}
\footnotesize
\begin{tabular}{@{}cl rrr@{}}
\toprule
 & & \multicolumn{3}{c@{}}{RMSE [mm]}\\
\cmidrule(l){3-5}
$n$ & Controller & Proposed & Const.\ stiff. & No pneu.\\
\midrule
\multirow{4}{*}{1} & FF & 7.4 & 23.0 & --\\
 & NMPC & 5.3 & 21.0 & 6.4\\
 & SA-LTV-MPC & 5.6 & 22.1 & 4.8\\
 & RS-LTV-MPC & \textbf{5.2} & 22.0 & 5.6\\
\midrule
\multirow{4}{*}{2} & FF & 16.9 & 71.2 & --\\
 & NMPC & 21.0 & 76.4 & 25.8\\
 & SA-LTV-MPC & 15.6 & 72.0 & 16.3\\
 & RS-LTV-MPC & \textbf{15.3} & 72.2 & 16.5\\
\midrule
\multirow{4}{*}{3} & FF & 36.8 & 91.8 & --\\
 & NMPC & 61.0 & 114.4 & 82.6\\
 & SA-LTV-MPC & \textbf{28.5} & 75.7 & 29.1\\
 & RS-LTV-MPC & 31.1 & 85.2 & 33.9\\
\bottomrule
\end{tabular}

\vspace{2pt}
\parbox{\columnwidth}{\footnotesize Best proposed RMSE per $n$ in bold.}
\end{table}

\begin{figure*}[t]
\centering
\includegraphics[width=\textwidth]{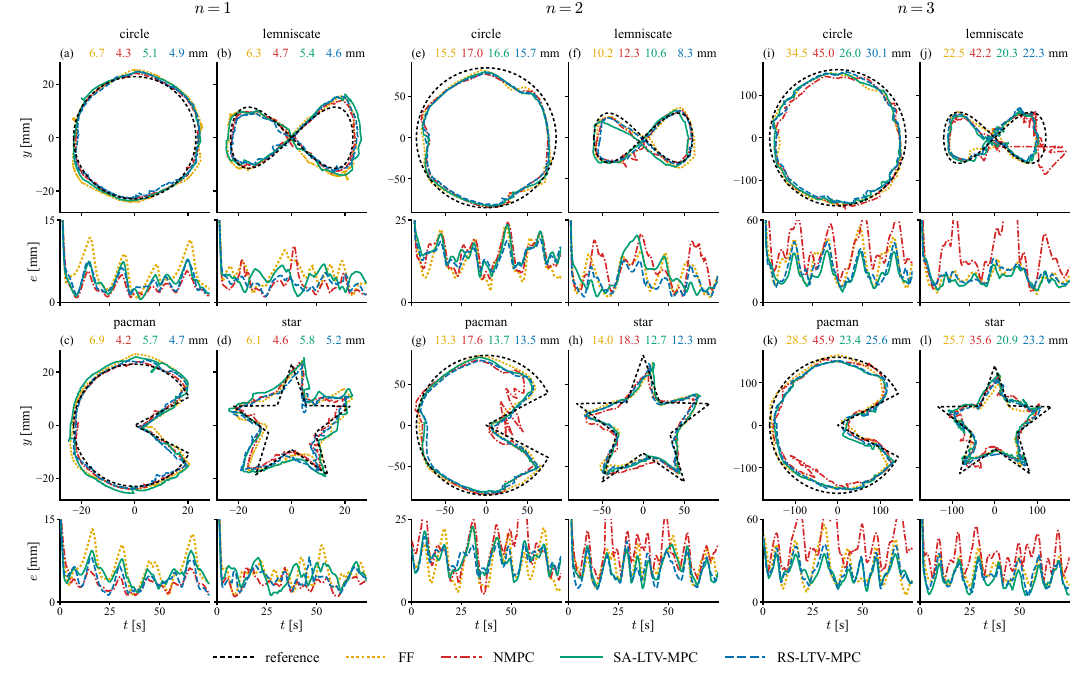}
\caption{Experimental tracking of four reference trajectories at $T=50$~s for $n=1,2,3$ segments (left to right). For each case, the upper plot shows a top view of the final lap, with each controller's tip RMSE (mm) computed over the full run from rest. The lower plot shows the RMS of the tip tracking error $e$ over the same run.}
\label{fig:tracking}
\end{figure*}

\begin{figure*}[t]
\centering
\includegraphics[width=\textwidth]{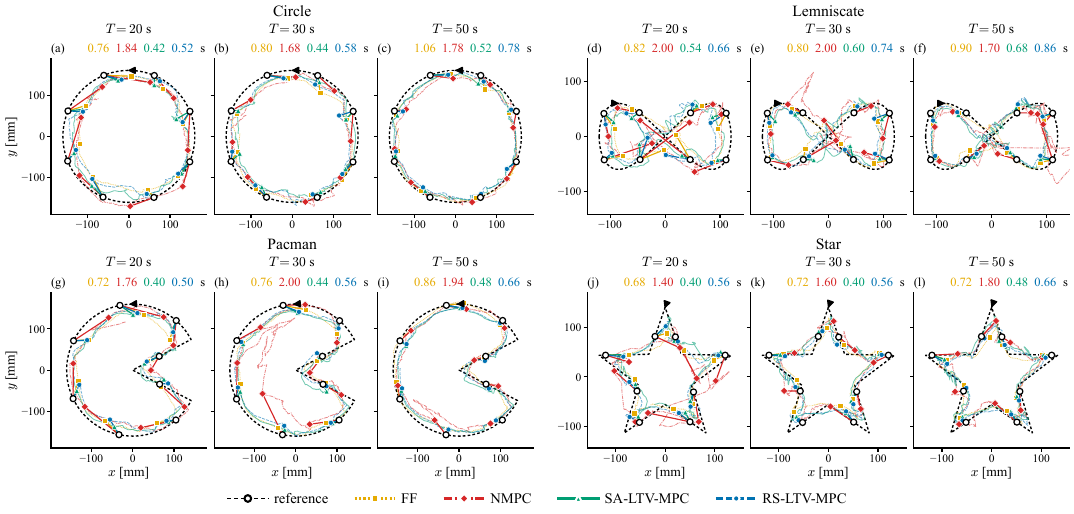}
\caption{Tracking delay in the experiments with three segments: top views of the last lap of (a)--(c) the circle, (d)--(f) the lemniscate, (g)--(i) the pacman, and (j)--(l) the star at the three reference periods, with the tip of each controller and the reference at eight instants joined by lines and the fitted delays $\tau$ [s] of the four controllers above each panel.}
\label{fig:lag}
\end{figure*}

\begin{figure}[t]
\centering
\includegraphics[width=\columnwidth]{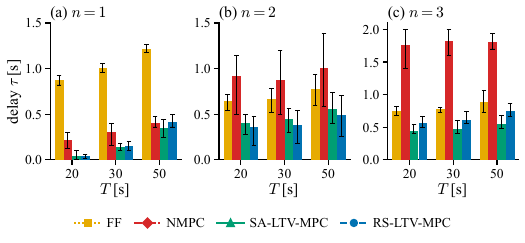}
\caption{Tracking delay $\tau$ versus the reference period for $n=1,2,3$, mean over the four reference types with its range over the types.}
\label{fig:delay}
\end{figure}

\subsection{Experimental Results}
\label{sec:exp_tracking}
We ran every combination of reference type, reference period, controller, model, and segment count on the hardware, and logged the tip position, the reference, and the commanded and measured pressures of each run at 50~Hz. Supplementary Video~2 shows the four controllers tracking the four reference types with the two- and three-segment arms. Table~\ref{tab:runs} lists the RMSE of every run with the proposed model, its mean over the 12 runs of each controller and $n$ relative to FF, and the computation time per update, and Fig.~\ref{fig:tracking} shows the runs at $T=50$~s as a representative case. Both LTV-MPCs achieved lower tracking RMSE than FF in all 12 runs for $n=1$ and $n=3$ and in 9 of the 12 runs each for $n=2$, whereas which MPC was the most accurate depended on what fitted into the 20-ms control period. With one segment, all three MPCs renewed their command in every period and were almost equally accurate. RS-LTV-MPC was the best on average and the NMPC, whose prediction has the highest fidelity, at the slowest reference. With two segments, RS-LTV-MPC was again the most accurate, as its stage-wise models follow the change of the input gain along the horizon, which the single affine model of SA-LTV-MPC misses, and it still ran in real time. With three segments, the OCP grows with the numbers of inputs and states, so each update of RS-LTV-MPC took 37.8~ms, longer than the 20-ms control period, and its commands acted on slightly outdated states, whereas SA-LTV-MPC, at 19.9~ms per update, still ran in real time and was the most accurate, in all 12 runs. The NMPC, whose updates took several hundred milliseconds for $n\ge2$, acted on outdated states and fell behind FF.

The LTV-MPCs mainly improve the tracking by reducing the lag of the open loop. Without feedback, the tip lags behind the reference, producing a recurring pattern in the tracking error over successive laps in Fig.~\ref{fig:tracking}. For $n\ge2$ the error of the NMPC oscillates even more strongly, because its slow updates let the tip fall further behind. Fig.~\ref{fig:lag} illustrates the lag for the three-segment arm by marking the measured and reference tip positions at eight common instants during the final lap of each path. Fig.~\ref{fig:delay} summarizes the fitted tracking delays $\tau$, averaged over the four paths. For every tested reference period and segment count, both LTV-MPCs achieve a shorter mean tracking delay than FF. Averaged over the 12 runs of each segment count, SA-LTV-MPC reduces the mean delay of FF by 83\%, 32\%, and 40\% and RS-LTV-MPC by 81\%, 41\%, and 20\% for $n=1,2,3$, respectively. NMPC exhibits the longest mean delays for $n\geq 2$. At reference periods of $T=20$, 30, and 50~s, the LTV-MPCs reduced tracking RMSE by up to 34\%, 28\%, and 25\% relative to FF and by up to 56\%, 54\%, and 46\% relative to NMPC, respectively. The largest reductions occurred at $T=20$~s, highlighting the advantage of the LTV-MPCs when tracking faster-varying references.

Finally, we conduct an ablation study to evaluate how the proposed stiffness law and pressure dynamics contribute to tracking accuracy. Table~\ref{tab:accuracy} compares the proposed model with two variants. One replaces the proposed stiffness law with constant stiffness (Const.\ stiff.), and the other omits pressure dynamics by setting $P=P^\star$ (No pneu.). Each ablation is applied throughout the controller, including configuration estimation, feedforward computation, linearization, and the OCP, as applicable. Constant stiffness increased tracking RMSE in all 12 runs for every controller and segment count, raising the mean RMSE to approximately two to five times that obtained with the proposed stiffness law. This degradation is consistent with the larger static tip errors of the constant-stiffness model and the absence of integral action to compensate for persistent offsets. Omitting pressure dynamics increased the mean RMSE of the LTV-MPCs by less than 10\% in most cases. 

\begin{figure*}[t]
\centering
\includegraphics[width=\textwidth]{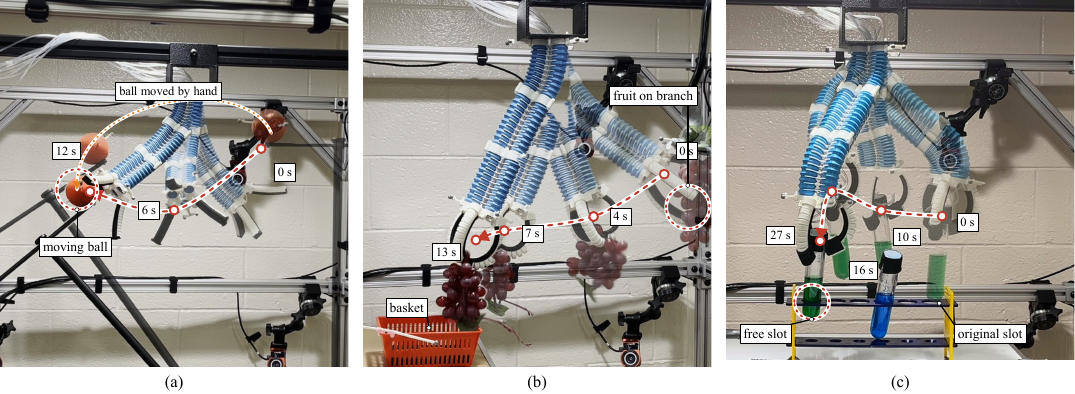}
\caption{Demonstrations with the three-segment arm and a pneumatic gripper. (a) Catching a handheld ball at the right, carried across the workspace by hand (dotted arrow), and again at the left. (b) Picking grapes from a branch and placing them into a basket. (c) Moving a test tube over its neighbor into the free slot of a rack.}
\label{fig:demos}
\end{figure*}

\subsection{Demonstrations}
\label{sec:exp_demos}
Figure~\ref{fig:demos} and Supplementary Video~3 show three manipulation tasks performed by the three-segment arm equipped with a pneumatic gripper.\footnote{Video: \url{https://youtu.be/ZDeTn9TIUkw} (Supplementary Videos~1--3 in one video; the demonstrations start at 3:52).} The gripper is actuated independently through the tenth channel of the pneumatic system. Its inner contact surfaces are lined with a high-friction material (TB641, 3M) whose dense elastomeric microprotrusions help prevent slippage. All three tasks use the same tracking controller, SA-LTV-MPC, with task-specific motion specified by the tip reference. We generate the tip position and velocity references from a polynomial trajectory that connects the starting and target positions with zero velocity at the target. The MPC tracks the updated reference.

\subsubsection{Moving-Ball Catching}
As shown in Fig.~\ref{fig:demos}(a), a person moves a ball through the workspace and briefly holds it stationary for grasping. Motion capture provides the ball position for updating the tip reference in real time. With the same weights as in the trajectory-tracking experiments, SA-LTV-MPC guides the gripper toward the moving ball. Once the ball is between the fingers, the gripper closes, holds it for 2~s, and releases it. The arm reached and grasped the ball in all 20 trials.

\subsubsection{Fruit Pick-and-Place}
As shown in Fig.~\ref{fig:demos}(b), the arm picks artificial fruits of different shapes from a branch and deposits them in a basket. The fruit and basket locations vary across trials, and motion capture provides the positions of the fruit attachment and basket. Under SA-LTV-MPC, the arm approaches and grasps the fruit, then pulls it free. The gripper maintains its hold under the pulling load, and the sudden release induces transient oscillations in the arm. Once the oscillations subside under closed-loop control, the arm moves to the basket and releases the fruit.

\subsubsection{Test-Tube Rearrangement}
As shown in Fig.~\ref{fig:demos}(c), the arm rearranges two test tubes in a rack. We augment the static feedforward computation in Eq.~\eqref{eq:ff} with an orientation constraint that keeps the gripper pointing vertically downward during extraction and insertion. The redundancy of the three-segment arm allows it to maintain this alignment while positioning the gripper at each slot. As the fingers move into and out of the slots, we adjust the position reference using the measured finger positions.

These demonstrations show that the arm and gripper can safely handle delicate objects and that the control framework provides accurate task-space control in real time.

\section{Conclusion}
\label{sec:conclusion}
This article presented a modular soft robotic arm built from 3D-printed pneumatic bellows and a configuration-aware task-space MPC framework that uses tip and chamber-pressure feedback. Each segment achieves a length ratio of 3.2 and an axial payload-to-weight ratio of 101. In a redundant arm, different internal configurations can produce different tip accelerations at the same measured tip state and chamber pressures. To account for this ambiguity, the controller conditions its predictions on an estimate of the arm's configuration and velocity. The extended PCC model propagates this estimate, and tip measurements correct it. The model captures axial extensibility, direction- and pressure-dependent stiffness, and pneumatic dynamics. Parameters identified on a single segment were used directly in the two- and three-segment arms. In hardware experiments, the best LTV-MPC for each segment count reduced mean tracking RMSE relative to open-loop feedforward by 29\%, 10\%, and 22\% for one, two, and three segments, respectively, primarily by reducing tracking delay. On the three-segment arm, SA-LTV-MPC achieved the lowest RMSE in all 12 runs, with a mean update time of 19.9~ms. The mean update times of NMPC and RS-LTV-MPC exceeded the 20-ms control period. Model fidelity also affected tracking. Replacing the proposed stiffness law with constant stiffness increased mean RMSE by factors of 1.9--4.7 across controllers and segment counts. In manipulation demonstrations, SA-LTV-MPC guided the three-segment arm to grasp a handheld ball in all 20 trials and pick fruit from a branch. SA-LTV-
MPC with orientation-constrained feedforward enabled the arm to rearrange test tubes in a rack.

Future work will investigate offset-free MPC to compensate for steady-state offsets due to model mismatch and data-driven predictive control~\cite{wang2026velocity} to capture hysteresis, drift, and unknown external payloads while retaining the modular physical model. Extending MPC to track both tip position and gripper orientation would bring alignment-sensitive tasks such as test-tube rearrangement into closed-loop control. Onboard proprioceptive sensing~\cite{meng2023spring,fan2024vacuum,ku2024soft} could provide tip position and velocity estimates for feedback, reducing reliance on external motion capture.

\appendix[Derivation of the Affine Tip-Acceleration Model]
\label{sec:app_affine}
This appendix derives the affine model of Eq.~\eqref{eq:affine_tip} from the linearized correction maps of Eq.~\eqref{eq:local_closure} and the first-order acceleration model of Eq.~\eqref{eq:qddot_lin}. With the perturbation $\delta x_p=x_p-\bar x_p$ of the task-space state from the anchor state $\bar x_p$, these maps give the perturbations of the configuration and its velocity as follows:
\begin{equation}
\begin{aligned}
q-\bar q&=\bar J^{\dagger}\big(p-h(\bar q)\big)=S_p\,\delta x_p,\\
\dot q-\dot{\bar q}&=\bar J^{\dagger}\dot p+\bar N\dot{\bar q}-\dot{\bar q}=\bar J^{\dagger}\big(\dot p-\bar J\dot{\bar q}\big)=S_v\,\delta x_p,
\end{aligned}
\label{eq:app_perturb}
\end{equation}
where $S_p=[\bar J^{\dagger},0]$ and $S_v=[0,\bar J^{\dagger}]$, and the second line follows from $\bar N=I-\bar J^{\dagger}\bar J$. Substituting Eq.~\eqref{eq:app_perturb} into Eq.~\eqref{eq:qddot_lin} gives $\ddot q$ in terms of the task-space perturbation as follows:
\begin{equation}
\ddot q\approx\bar a+\big(\bar A_qS_p+\bar A_{\dot q}S_v\big)\delta x_p+\bar B_P\big(P-\bar P\big).
\label{eq:app_qddot}
\end{equation}
Because $\bar M=M(\bar q)$, the anchor acceleration $\bar a$ equals that of the nonlinear model, and the frozen inertia affects only the sensitivities of Eq.~\eqref{eq:frozen}. With the Jacobian held at $\bar J$, Eq.~\eqref{eq:pddot_chain} gives the tip acceleration as follows:
\begin{equation}
\ddot p\approx\bar J\ddot q+r_J(x_p),\qquad r_J(x_p)=\dot J(\bar q,\dot q)\,\dot q,
\label{eq:app_pddot}
\end{equation}
where $\dot q$ is given by Eq.~\eqref{eq:local_closure} and therefore depends on $\dot p$. The term $r_J$ is quadratic in $\dot q$, so it is linearized around $\bar x_p$, where $\dot q=\dot{\bar q}$, as follows:
\begin{equation}
\begin{gathered}
r_J(x_p)\approx\bar r_J+\bar A_J\,\delta x_p,\\
\bar r_J=\dot J(\bar q,\dot{\bar q})\,\dot{\bar q},\qquad
\bar A_J=\left.\frac{\partial r_J}{\partial x_p}\right|_{\bar x_p}.
\end{gathered}
\label{eq:app_rJ}
\end{equation}
Substituting Eqs.~\eqref{eq:app_qddot} and~\eqref{eq:app_rJ} into Eq.~\eqref{eq:app_pddot} gives $\ddot p\approx\bar J\bar a+\bar r_J+[\bar J(\bar A_qS_p+\bar A_{\dot q}S_v)+\bar A_J]\,\delta x_p+\bar J\bar B_P(P-\bar P)$, and expanding $\delta x_p=x_p-\bar x_p$ gives the affine model of Eq.~\eqref{eq:affine_tip}, whose coefficients are given as follows:
\begin{equation}
\begin{aligned}
A_k&=\bar J\big(\bar A_qS_p+\bar A_{\dot q}S_v\big)+\bar A_J,\\
B_k&=\bar J\bar B_P,\\
c_k&=\bar J\bar a+\bar r_J-A_k\bar x_p-B_k\bar P.
\end{aligned}
\label{eq:app_coeffs}
\end{equation}
The same steps at each stage anchor of Eq.~\eqref{eq:rs_anchor}, with $\bar M_j=M(\bar q_j)$ and $\bar J_j=J(\bar q_j)$, give the stage models $\theta_{k,j}$ of RS-LTV-MPC.

\bibliographystyle{IEEEtran}
\bibliography{references_TRO}

@article{rus2015design,
  title={Design, fabrication and control of soft robots},
  author={Rus, Daniela and Tolley, Michael T},
  journal={Nature},
  volume={521},
  number={7553},
  pages={467--475},
  year={2015}
}

@article{dellasantina2023,
  title={Model-Based Control of Soft Robots: A Survey of the State of the Art and Open Challenges},
  author={Della Santina, Cosimo and Duriez, Christian and Rus, Daniela},
  journal={IEEE Control Syst. Mag.},
  volume={43},
  number={3},
  pages={30--65},
  year={2023},
  doi={10.1109/MCS.2023.3253419}
}

@article{xie2023soft,
  title={Soft robotic arm with extensible stiffening layer},
  author={Xie, Zhexin and Mohanakrishnan, Muralidharan and Wang, Peiyi and Liu, Jiaqi and Xin, Wenci and Tang, Zhiqiang and Wen, Li and Laschi, Cecilia},
  journal={IEEE Robot. Autom. Lett.},
  volume={8},
  number={6},
  pages={3597--3604},
  year={2023}
}

@article{hashem2020design,
  title={Design and characterization of a bellows-driven soft pneumatic actuator},
  author={Hashem, Ryman and Stommel, Martin and Cheng, Leo K and Xu, Weiliang},
  journal={IEEE/ASME Trans. Mechatronics},
  volume={26},
  number={5},
  pages={2327--2338},
  year={2021},
  doi={10.1109/TMECH.2020.3037643}
}

@inproceedings{lv2025multisegment,
  title={Multi-Segment Soft Robot Control Via Deep {Koopman}-Based Model Predictive Control},
  author={Lv, Lei and Liu, Lei and Bao, Lei and Sun, Fuchun and Dong, Jiahong and Zhang, Jianwei and Shan, Xuemei and Sun, Kai and Huang, Hao and Luo, Yu},
  booktitle={Proc. IEEE Int. Conf. Robot. Autom.},
  pages={9266--9272},
  year={2025},
  doi={10.1109/ICRA55743.2025.11127925}
}

@article{ku2024soft,
  title={Soft modularized robotic arm for safe human--robot interaction based on visual and proprioceptive feedback},
  author={Ku, Subyeong and Song, Byung-Hyun and Park, Taejun and Lee, Younghoon and Park, Yong-Lae},
  journal={Int. J. Robot. Res.},
  volume={43},
  number={8},
  pages={1128--1150},
  year={2024},
  doi={10.1177/02783649241227249}
}

@article{tawk20193d,
  title={{3D} printable linear soft vacuum actuators: their modeling, performance quantification and application in soft robotic systems},
  author={Tawk, Charbel and Spinks, Geoffrey M and in het Panhuis, Marc and Alici, Gursel},
  journal={IEEE/ASME Trans. Mechatronics},
  volume={24},
  number={5},
  pages={2118--2129},
  year={2019}
}

@inproceedings{yao2025jammit,
  title={{JAMMit!} {M}onolithic {3D}-printing of a bead jamming soft pneumatic arm},
  author={Yao, Yao and Westermann, Maximilian and Pontin, Marco and Albini, Alessandro and Maiolino, Perla},
  booktitle={Proc. IEEE Int. Conf. Soft Robot.},
  pages={1--6},
  year={2025},
  doi={10.1109/RoboSoft63089.2025.11020839}
}

@article{hong2026model,
  title={Model-based control of proprioceptive origami actuators for pneumatic manipulation},
  author={Hong, Taehwa and Yang, Jinkyu and Park, Yong-Lae},
  journal={Int. J. Robot. Res.},
  volume={45},
  number={4},
  pages={670--692},
  year={2026},
  doi={10.1177/02783649251366323}
}

@article{li20223d,
  title={A {3D} printed variable cross-section pneumatic soft manipulator with high-precision positioning capability: Design and control implementation},
  author={Li, Xianglong and Zheng, Tianjiao and Sui, Dongbao and Lin, Nengxu and Zhang, Qinghua and Zhao, Jie and Zhu, Yanhe},
  journal={Sens. Actuators A, Phys.},
  volume={342},
  pages={113644},
  year={2022},
  doi={10.1016/j.sna.2022.113644}
}

@article{fan2024vacuum,
  title={Vacuum-driven parallel continuum robots with self-sensing origami linkages},
  author={Fan, Weicheng and Wang, Jiaqi and Zhang, Zhuang and Chen, Genliang and Wang, Hao},
  journal={IEEE/ASME Trans. Mechatronics},
  volume={29},
  number={5},
  pages={3370--3380},
  year={2024},
  doi={10.1109/TMECH.2023.3340152}
}

@article{meng2023spring,
  title={Spring-{IMU} fusion-based proprioception for feedback control of soft manipulators},
  author={Meng, Yinan and Fang, Guoxin and Yang, Jiong and Guo, Yuhu and Wang, Charlie C. L.},
  journal={IEEE/ASME Trans. Mechatronics},
  volume={29},
  number={2},
  pages={832--842},
  year={2024},
  doi={10.1109/TMECH.2023.3320980}
}

@article{liang2024design,
  title={Design and kinematic modeling of a pneumatic soft bellow-type wrist},
  author={Liang, Jialong and Huang, Xinjia and Luo, Kai and Song, Zenan and Yang, Yang and Chen, Feifei},
  journal={IEEE Robot. Autom. Lett.},
  volume={9},
  number={7},
  pages={6312--6319},
  year={2024},
  doi={10.1109/LRA.2024.3405384}
}

@article{huang2024foam,
  title={Foam-embedded soft robotic joint with inverse kinematic modeling by iterative self-improving learning},
  author={Huang, Anlun and Cao, Yongxi and Guo, Jiajie and Fang, Zhonggui and Su, Yinyin and Liu, Sicong and Yi, Juan and Wang, Hongqiang and Dai, Jian S. and Wang, Zheng},
  journal={IEEE Robot. Autom. Lett.},
  volume={9},
  number={2},
  pages={1756--1763},
  year={2024},
  doi={10.1109/LRA.2024.3349831}
}

@article{tang2023performance,
  title={Performance enhancement of the soft robotic segment for a trunk-like arm},
  author={Tang, Shaowu and Tang, Kailuan and Wu, Shijian and Xiao, Yin and Liu, Sicong and Yi, Juan and Wang, Zheng},
  journal={Front. Robot. AI},
  volume={10},
  pages={1210217},
  year={2023},
  doi={10.3389/frobt.2023.1210217}
}

@article{chen2019design,
  title={Design and modeling of an extensible soft robotic arm},
  author={Chen, Xiaojiao and Guo, Yaoxin and Duanmu, Dehao and Zhou, Jianshu and Zhang, Wei and Wang, Zheng},
  journal={IEEE Robot. Autom. Lett.},
  volume={4},
  number={4},
  pages={4208--4215},
  year={2019},
  doi={10.1109/LRA.2019.2929994}
}

@article{takane2016mechanical,
  title={A mechanical approach to realize reflexive omnidirectional bending motion for pneumatic continuum robots},
  author={Takane, Eri and Tadakuma, Kenjiro and Yamamoto, Tomonari and Konyo, Masashi and Tadokoro, Satoshi},
  journal={ROBOMECH J.},
  volume={3},
  number={1},
  pages={28},
  year={2016},
  doi={10.1186/s40648-016-0067-x}
}

@article{ansari2017towards,
  title={Towards the development of a soft manipulator as an assistive robot for personal care of elderly people},
  author={Ansari, Yasmin and Manti, Mariangela and Falotico, Egidio and Mollard, Yoan and Cianchetti, Matteo and Laschi, Cecilia},
  journal={Int. J. Adv. Robot. Syst.},
  volume={14},
  number={2},
  pages={1729881416687132},
  year={2017},
  doi={10.1177/1729881416687132}
}

@article{papadakis2024octopus,
  title={An octopus-inspired soft pneumatic robotic arm},
  author={Papadakis, Emmanouil and Tsakiris, Dimitris P. and Sfakiotakis, Michael},
  journal={Biomimetics},
  volume={9},
  number={12},
  pages={773},
  year={2024},
  doi={10.3390/biomimetics9120773}
}

@article{jiang2021hierarchical,
  title={Hierarchical control of soft manipulators towards unstructured interactions},
  author={Jiang, Hao and Wang, Zhanchi and Jin, Yusong and Chen, Xiaotong and Li, Peijin and Gan, Yinghao and Lin, Sen and Chen, Xiaoping},
  journal={Int. J. Robot. Res.},
  volume={40},
  number={1},
  pages={411--434},
  year={2021},
  doi={10.1177/0278364920979367}
}

@article{gong2021soft,
  title={A soft manipulator for efficient delicate grasping in shallow water: Modeling, control, and real-world experiments},
  author={Gong, Zheyuan and Fang, Xi and Chen, Xingyu and Cheng, Jiahui and Xie, Zhexin and Liu, Jiaqi and Chen, Bohan and Yang, Hui and Kong, Shihan and Hao, Yufei and Wang, Tianmiao and Yu, Junzhi and Wen, Li},
  journal={Int. J. Robot. Res.},
  volume={40},
  number={1},
  pages={449--469},
  year={2021},
  doi={10.1177/0278364920917203}
}

@article{nguyen2019soft,
  title={Soft poly-limbs: Toward a new paradigm of mobile manipulation for daily living tasks},
  author={Nguyen, Pham Huy and Sparks, Curtis and Nuthi, Sai G. and Vale, Nicholas M. and Polygerinos, Panagiotis},
  journal={Soft Robot.},
  volume={6},
  number={1},
  pages={38--53},
  year={2019},
  doi={10.1089/soro.2018.0065}
}

@inproceedings{nguyen2019fabric,
  title={Fabric soft poly-limbs for physical assistance of daily living tasks},
  author={Nguyen, Pham H. and Imran Mohd, I. B. and Sparks, Curtis and Arellano, Francisco L. and Zhang, Wenlong and Polygerinos, Panagiotis},
  booktitle={Proc. IEEE Int. Conf. Robot. Autom.},
  pages={8429--8435},
  year={2019},
  doi={10.1109/ICRA.2019.8794294}
}

@article{giannaccini2018novel,
  title={Novel design of a soft lightweight pneumatic continuum robot arm with decoupled variable stiffness and positioning},
  author={Giannaccini, Maria Elena and Xiang, Chaoqun and Atyabi, Adham and Theodoridis, Theo and Nefti-Meziani, Samia and Davis, Steve},
  journal={Soft Robot.},
  volume={5},
  number={1},
  pages={54--70},
  year={2018},
  doi={10.1089/soro.2016.0066}
}

@inproceedings{jiang2016design,
  title={Design and simulation analysis of a soft manipulator based on honeycomb pneumatic networks},
  author={Jiang, Hao and Liu, Xinghua and Chen, Xiaotong and Wang, Zhanchi and Jin, Yusong and Chen, Xiaoping},
  booktitle={Proc. IEEE Int. Conf. Robot. Biomimetics},
  pages={350--356},
  year={2016},
  doi={10.1109/ROBIO.2016.7866347}
}

@article{ranzani2016soft,
  title={A soft modular manipulator for minimally invasive surgery: Design and characterization of a single module},
  author={Ranzani, Tommaso and Cianchetti, Matteo and Gerboni, Giada and De Falco, Iris and Menciassi, Arianna},
  journal={IEEE Trans. Robot.},
  volume={32},
  number={1},
  pages={187--200},
  year={2016},
  doi={10.1109/TRO.2015.2507160}
}

@article{laschi2016soft,
  title={Soft robotics: Technologies and systems pushing the boundaries of robot abilities},
  author={Laschi, Cecilia and Mazzolai, Barbara and Cianchetti, Matteo},
  journal={Sci. Robot.},
  volume={1},
  number={1},
  pages={eaah3690},
  year={2016},
  doi={10.1126/scirobotics.aah3690}
}

@article{shi2025static,
  title={A static modeling and evaluation framework for soft continuum robots with reinforced chambers},
  author={Shi, Jialei and Jin, Hanyu and Abad, Sara-Adela and Gaozhang, Wenlong and Shi, Ge and Wurdemann, Helge A.},
  journal={IEEE Trans. Robot.},
  volume={41},
  pages={6419--6439},
  year={2025},
  doi={10.1109/TRO.2025.3626601}
}

@article{yang2025high,
  title={High-tolerance soft-rigid gripper for low-damage robotic strawberry harvesting},
  author={Yang, Lichao and Li, Haitao and Lin, Sen and Xiong, Ya},
  journal={IEEE Robot. Autom. Lett.},
  volume={11},
  number={1},
  pages={121--128},
  year={2025}
}

@article{cianchetti2014soft,
  title={Soft robotics technologies to address shortcomings in today's minimally invasive surgery: The {STIFF-FLOP} approach},
  author={Cianchetti, Matteo and Ranzani, Tommaso and Gerboni, Giada and Nanayakkara, Thrishantha and Althoefer, Kaspar and Dasgupta, Prokar and Menciassi, Arianna},
  journal={Soft Robot.},
  volume={1},
  number={2},
  pages={122--131},
  year={2014},
  doi={10.1089/soro.2014.0001}
}

@article{giri2011continuum,
  title={Continuum robots and underactuated grasping},
  author={Giri, N. and Walker, I.},
  journal={Mech. Sci.},
  volume={2},
  number={1},
  pages={51--58},
  year={2011},
  doi={10.5194/ms-2-51-2011}
}

@inproceedings{mcmahan2006field,
  title={Field trials and testing of the {OctArm} continuum manipulator},
  author={McMahan, W. and Chitrakaran, V. and Csencsits, M. and Dawson, D. and Walker, I. D. and Jones, B. A. and Pritts, M. and Dienno, D. and Grissom, M. and Rahn, C. D.},
  booktitle={Proc. IEEE Int. Conf. Robot. Autom.},
  pages={2336--2341},
  year={2006},
  doi={10.1109/ROBOT.2006.1642051}
}

@inproceedings{walker2005continuum,
  title={Continuum robot arms inspired by cephalopods},
  author={Walker, Ian D. and Dawson, Darren M. and Flash, Tamar and Grasso, Frank W. and Hanlon, Roger T. and Hochner, Binyamin and Kier, William M. and Pagano, Christopher C. and Rahn, Christopher D. and Zhang, Qiming M.},
  booktitle={Proc. SPIE Unmanned Ground Vehicle Technology VII},
  volume={5804},
  pages={303--314},
  year={2005},
  doi={10.1117/12.606201}
}

@article{webster2010design,
  title={Design and kinematic modeling of constant curvature continuum robots: A review},
  author={Webster III, Robert J and Jones, Bryan A},
  journal={Int. J. Robot. Res.},
  volume={29},
  number={13},
  pages={1661--1683},
  year={2010}
}

@article{godage2016dynamics,
  title={Dynamics for variable length multisection continuum arms},
  author={Godage, I. S. and Medrano-Cerda, G. A. and Branson, D. T. and Guglielmino, E. and Caldwell, D. G.},
  journal={Int. J. Robot. Res.},
  volume={35},
  number={6},
  pages={695--722},
  year={2016}
}

@article{della2020model,
  title={Model-based dynamic feedback control of a planar soft robot: trajectory tracking and interaction with the environment},
  author={Della Santina, Cosimo and Katzschmann, Robert K and Bicchi, Antonio and Rus, Daniela},
  journal={Int. J. Robot. Res.},
  volume={39},
  number={4},
  pages={490--513},
  year={2020},
  doi={10.1177/0278364919897292}
}

@inproceedings{katzschmann2019dynamic,
  title={Dynamic motion control of multi-segment soft robots using piecewise constant curvature matched with an augmented rigid body model},
  author={Katzschmann, Robert K and Della Santina, Cosimo and Toshimitsu, Yasunori and Bicchi, Antonio and Rus, Daniela},
  booktitle={Proc. IEEE Int. Conf. Soft Robot.},
  pages={454--461},
  year={2019}
}

@article{della2020improved,
  title={On an improved state parametrization for soft robots with piecewise constant curvature and its use in model based control},
  author={Della Santina, Cosimo and Bicchi, Antonio and Rus, Daniela},
  journal={IEEE Robot. Autom. Lett.},
  volume={5},
  number={2},
  pages={1001--1008},
  year={2020}
}

@article{till2019real,
  title={Real-time dynamics of soft and continuum robots based on {C}osserat rod models},
  author={Till, John and Aloi, Vincent and Rucker, Caleb},
  journal={Int. J. Robot. Res.},
  volume={38},
  number={6},
  pages={723--746},
  year={2019}
}

@article{falkenhahn2015dynamic,
  title={Dynamic modeling of bellows-actuated continuum robots using the {E}uler--{L}agrange formalism},
  author={Falkenhahn, Valentin and Mahl, Tobias and Hildebrandt, Alexander and Neumann, R{\"u}diger and Sawodny, Oliver},
  journal={IEEE Trans. Robot.},
  volume={31},
  number={6},
  pages={1483--1496},
  year={2015}
}

@article{li2024disturbance,
  title={Disturbance-adaptive tapered soft manipulator with precise motion controller for enhanced task performance},
  author={Li, Xianglong and Xiong, Quan and Sui, Dongbao and Zhang, Qinghua and Li, Hongwu and Wang, Ziqi and Zheng, Tianjiao and Wang, Hesheng and Zhao, Jie and Zhu, Yanhe},
  journal={IEEE Trans. Robot.},
  volume={40},
  pages={3581--3601},
  year={2024},
  doi={10.1109/TRO.2024.3420802}
}

@inproceedings{spinelli2022unified,
  title={A Unified and Modular Model Predictive Control Framework for Soft Continuum Manipulators under Internal and External Constraints},
  author={Spinelli, Filippo A. and Katzschmann, Robert K.},
  booktitle={Proc. IEEE/RSJ Int. Conf. Intell. Robots Syst.},
  pages={9393--9400},
  year={2022},
  doi={10.1109/IROS47612.2022.9981702}
}

@article{falkenhahn2017dynamic,
  title={Dynamic Control of the Bionic Handling Assistant},
  author={Falkenhahn, Valentin and Hildebrandt, Alexander and Neumann, R{\"u}diger and Sawodny, Oliver},
  journal={IEEE/ASME Trans. Mechatronics},
  volume={22},
  number={1},
  pages={6--17},
  year={2017},
  doi={10.1109/TMECH.2016.2605820}
}

@inproceedings{zhakatayev2017successive,
  author={Zhakatayev, Altay and Rakhim, Bexultan and Adiyatov, Olzhas and Baimyshev, Almaskhan and Varol, Huseyin Atakan},
  title={Successive Linearization Based Model Predictive Control of Variable Stiffness Actuated Robots},
  booktitle={Proc. IEEE Int. Conf. Adv. Intell. Mechatronics},
  pages={1774--1779},
  year={2017},
  doi={10.1109/AIM.2017.8014275}
}

@article{bruder2021,
  title={Data-Driven Control of Soft Robots Using {Koopman} Operator Theory},
  author={Bruder, Daniel and Fu, Xun and Gillespie, R. Brent and Remy, C. David and Vasudevan, Ram},
  journal={IEEE Trans. Robot.},
  volume={37},
  number={3},
  pages={948--961},
  year={2021},
  doi={10.1109/TRO.2020.3038693}
}

@article{verschueren2022acados,
  title={acados---a modular open-source framework for fast embedded optimal control},
  author={Verschueren, Robin and Frison, Gianluca and Kouzoupis, Dimitris and Frey, Jonathan and van Duijkeren, Niels and Zanelli, Andrea and Novoselnik, Branimir and Albin, Thivaharan and Quirynen, Rien and Diehl, Moritz},
  journal={Math. Program. Comput.},
  volume={14},
  number={1},
  pages={147--183},
  year={2022},
  doi={10.1007/s12532-021-00208-8}
}

@article{andersson2019casadi,
  title={{CasADi}: a software framework for nonlinear optimization and optimal control},
  author={Andersson, Joel A E and Gillis, Joris and Horn, Greg and Rawlings, James B and Diehl, Moritz},
  journal={Math. Program. Comput.},
  volume={11},
  number={1},
  pages={1--36},
  year={2019},
  doi={10.1007/s12532-018-0139-4}
}

@inproceedings{mei2023simultaneous,
  title={Simultaneous Motion and Stiffness Control for Soft Pneumatic Manipulators Based on a {L}agrangian-Based Dynamic Model},
  author={Mei, Yu and Fairchild, Preston and Srivastava, Vaibhav and Cao, Changyong and Tan, Xiaobo},
  booktitle={Proc. American Control Conf.},
  pages={145--152},
  year={2023},
  doi={10.23919/ACC55779.2023.10156049}
}

@article{mei2026bipneu,
  title={{BiPneu}: Design and Control of a Bipolar-Pressure Pneumatic System for Soft Robots},
  author={Mei, Yu and Zhou, Xinyu and Naik, Vedant and Gao, Alan and Tan, Xiaobo},
  journal={IEEE/ASME Trans. Mechatronics},
  volume={31},
  number={4},
  pages={4620--4628},
  year={2026},
  doi={10.1109/TMECH.2026.3693622}
}

@article{habich2025generalizable,
  title={Generalizable and fast surrogates: Model predictive control of articulated soft robots using physics-informed neural networks},
  author={Habich, Tim-Lukas and Mohammad, Aran and Ehlers, Simon F. G. and Bensch, Martin and Seel, Thomas and Schappler, Moritz},
  journal={IEEE Trans. Robot.},
  volume={42},
  pages={619--636},
  year={2026},
  doi={10.1109/TRO.2025.3631818}
}

@article{kessler2026design,
  title={On the design of linear time varying model predictive control for trajectory stabilization},
  author={Kessler, Nicolas and Fagiano, Lorenzo},
  journal={Automatica},
  volume={183},
  pages={112577},
  year={2026},
  doi={10.1016/j.automatica.2025.112577}
}

@article{pilch2026dynamic,
  title={Dynamic modeling and control of an inextensible pneumatically actuated soft continuum manipulator},
  author={Pilch, Samuel and Menrad, Eva and Beger, Artem and Sawodny, Oliver},
  journal={Mechatronics},
  volume={115},
  pages={103462},
  year={2026},
  publisher={Elsevier}
}

@article{liu2026neural,
  title={Neural linear oscillator networks and their application to soft robots model learning and control},
  author={Liu, Jingyue and Shahabishalghouni, Ebrahim and Della Santina, Cosimo},
  journal={IEEE Robot. Autom. Lett.},
  year={2026},
  publisher={IEEE}
}

@article{wang2026velocity,
  title={Velocity-Form Data-Enabled Predictive Control of Soft Robots under Unknown External Payloads},
  author={Wang, Huanqing and Zhang, Kaixiang and Lee, Kyungjoon and Mei, Yu and Srivastava, Vaibhav and Sheng, Jun and Song, Ziyou and Li, Zhaojian},
  journal={IEEE Robot. Autom. Lett.},
  year={2026},
  publisher={IEEE}
}

@article{armanini2023soft,
  title={Soft robots modeling: A structured overview},
  author={Armanini, Costanza and Boyer, Fr{\'e}d{\'e}ric and Mathew, Anup Teejo and Duriez, Christian and Renda, Federico},
  journal={IEEE Trans. Robot.},
  volume={39},
  number={3},
  pages={1728--1748},
  year={2023},
  doi={10.1109/TRO.2022.3231360}
}

@article{boyer2021dynamics,
  title={Dynamics of continuum and soft robots: A strain parameterization based approach},
  author={Boyer, Fr{\'e}d{\'e}ric and Lebastard, Vincent and Candelier, Fabien and Renda, Federico},
  journal={IEEE Trans. Robot.},
  volume={37},
  number={3},
  pages={847--863},
  year={2021},
  doi={10.1109/TRO.2020.3036618}
}

@article{polygerinos2015modeling,
  title={Modeling of soft fiber-reinforced bending actuators},
  author={Polygerinos, Panagiotis and Wang, Zheng and Overvelde, Johannes T. B. and Galloway, Kevin C. and Wood, Robert J. and Bertoldi, Katia and Walsh, Conor J.},
  journal={IEEE Trans. Robot.},
  volume={31},
  number={3},
  pages={778--789},
  year={2015},
  doi={10.1109/TRO.2015.2428504}
}

\end{document}